\documentclass[11pt]{article}

\usepackage[preprint]{acl}

\usepackage{times}
\usepackage{latexsym}

\usepackage[T1]{fontenc}

\usepackage[utf8]{inputenc}

\usepackage{microtype}

\usepackage{inconsolata}

\usepackage{graphicx}
\usepackage{booktabs}
\usepackage{adjustbox}
\usepackage{capt-of}
\usepackage{amsmath}
\usepackage{tikz}
\usetikzlibrary{arrows.meta}
\usepackage{pgfplots}
\usepgfplotslibrary{groupplots}
\pgfplotsset{compat=1.18}
\usepackage{fvextra}
\fvset{breaksymbolleft={},breaksymbolright={}}

\title{TAGGRAPH v2: Hierarchical 5W Filtering for Auditable Agent Memory Retrieval}

\author{Yu-Shu Chen\thanks{ Equal contribution.} \quad Yu-Jung Liang\footnotemark[1] \quad Pengtao Xie \\
Department of Electrical and Computer Engineering\\
University of California, San Diego\\
La Jolla, CA 92093, USA \\
\texttt{\{yuc067,amliang,p1xie\}@ucsd.edu}
}

\begin{document}
\maketitle
\begin{abstract}
LLM agents must deliver relevant evidence from growing interaction histories within limited reader contexts. Preserved interactions can still be excluded during retrieval and context selection. TagGraph preserves source interactions and indexes them with grounded hierarchical Who, What, When, Where, Why, and Extra tags. Explicit candidate admission, ranking, and whole-body packing make evidence selection inspectable. Matched retrieval comparisons use frozen Qwen- and provisional Gemma-ingested LongMemEval-S-cleaned memories; some evaluation questions had informed earlier filter development. On 325 Qwen-ingested questions, TagGraph achieves 84.62\% QA accuracy versus 76.62\% for BM25, 74.46\% for MiniLM dense retrieval, and 81.85\% for hybrid. Baselines search the same notes with tags+body under a shared GPT-4.1-mini reader, judge, and context policy; mean source-body contexts are 5.8--6.0K tokens. Paired intervals support gains over BM25 and dense retrieval; the hybrid QA difference remains uncertain. Complete-evidence retrieval at top-12 improves over hybrid in both ingestion conditions. Tag-augmentation and all-notes controls support useful vocabulary and ordering signals; a vocabulary-preserving flat index reproduces candidate sets, while ancestor tag context helps ranking under some conditions. Most inspected LoCoMo failures occur after admission; historical ATANT traces identify blocked recovery. These results establish an evaluated memory-retrieval pipeline whose stage outputs connect performance to inspectable evidence-selection decisions.

\end{abstract}

\section{Introduction}
\label{sec:introduction}

LLM agents need persistent memory to answer questions about earlier interactions, maintain preferences, and remain consistent across sessions. As histories grow, retrieval selects past interactions to present within the answering model's context budget. Relevant information must therefore survive both memory construction and evidence selection: a stored interaction can still be excluded from the candidate pool, ranked below competing notes, or omitted during context packing. Effective memory requires preserving source evidence and delivering the relevant parts to the reader.

When memory construction and retrieval change together, answer accuracy alone cannot explain which choices improve evidence delivery or locate a failure. Extraction determines which concepts are indexed; matching determines which notes are admitted; ranking and packing determine which evidence reaches the reader. Comparing retrieval methods over shared memories, then varying individual decisions, can distinguish useful index content from the effects of candidate selection, ordering, and hierarchical relationships.

TagGraph preserves source bodies and indexes their concepts with grounded hierarchical Who, What, When, Where, Why, and Extra tags. Four-stage ingestion extracts role-attributed concepts, maps them into an ontology, and canonicalizes tags. A tag-to-note index connects concepts to sources; matching with recovery, ranking, and whole-body packing select evidence for the reader. Saved stage outputs expose where evidence survives or is lost.

We evaluate retrieval, answering, and component contributions on fixed Qwen- and provisional Gemma-ingested LongMemEval-S-cleaned memories \citep{wu2025longmemevalbenchmarkingchatassistants}. BM25, MiniLM dense retrieval, and hybrid search the same notes; Qwen QA shares the reader, judge, and packing contract. Tag-content, candidate-policy, and representation controls assess vocabulary, admission, and hierarchical relationships. LoCoMo \citep{maharana2024evaluatinglongtermconversationalmemory} and ATANT \citep{tanguturi2026atantevaluationframeworkai} provide complementary retrieval and diagnostic evidence under separately recorded profiles.

Matched evaluations support useful contributions from tag content and ordering. On 325 Qwen-ingested S-cleaned questions, TagGraph achieves 84.62\% QA accuracy, compared with 76.62\% for BM25, 74.46\% for MiniLM dense retrieval, and 81.85\% for hybrid, with mean source-body contexts of approximately 5.8--6.0K tokens. Paired 95\% intervals favor TagGraph over BM25 and dense retrieval; the hybrid QA interval includes zero. Complete-evidence retrieval improves over hybrid in both ingestion conditions. Adding tags also improves conventional retrieval, and the selected scorer preserves most of its retrieval performance when ranking all notes. A vocabulary-preserving flat index reproduces the selected candidate sets, while ancestor-context effects on ranking depend on ingestion condition and budget. These comparisons condition on the fixed configurations and their selection history (Section~\ref{sec:experiment-selection}).

We contribute: (1) source-preserving conversational memory with grounded hierarchical tags and explicit admission, ranking, and packing; (2) matched retrieval and QA comparisons with tag-content, candidate-policy, and representation controls; and (3) saved stage outputs and worked traces linking evidence losses to selection decisions.

\section{Related work}
\label{sec:related_work}

Agent-memory systems combine choices about what to preserve, how to organize it, and how to retrieve it \citep{hu2025memoryageaiagents,bei2025graphsmeetaiagents}. We organize the comparison around stored memory units, semantic fields, graph operations, and evidence evaluation.

\paragraph{Agent memory representations.}

The preserved memory unit determines which evidence remains available at retrieval time. Generative Agents store observations and reflections \citep{park2023generativeagentsinteractivesimulacra}, Mem0 extracts compact entries \citep{chhikara2025mem0buildingproductionreadyai}, and LycheeMemory V2 consolidates semantic segments into typed records \citep{li2026lycheememory}. Source preservation is also a retrieval design choice: RAW-RAG indexes overlapping source windows and expands selected windows to their original turns \citep{bao2026rawrag}. TagGraph retains each original interaction as a note and returns its complete body; generated 5W+Extra tags provide additional indexing and ranking signals. The preserved body and generated index can therefore be evaluated separately.

\paragraph{Structured and graph-based memory.}

Semantic fields provide useful cues across different memory tasks. The journalistic 5W1H framework extracts event attributes \citep{hamborg2019giveme5w1huniversalextractingmain}; MemoCue uses a 5W Recall Map to select cue-generation strategies that help people recall memories \citep{zhao2025memocue}. DimMem instead structures atomic agent memories into typed dimensional records, retaining source pointers and selectively recalling assistant context \citep{qiu2026dimmem}. TagGraph uses source-grounded 5W+Extra paths to index preserved interactions. Its distinction lies in the role of these fields within admission and ranking, rather than the use of 5W categories alone.

Graph-based systems use relations for summarization, relevance propagation, temporal representation, and memory organization. GraphRAG uses community summaries, HippoRAG propagates relevance through a knowledge graph, and Zep maintains temporal relations \citep{edge2025localglobalgraphrag,gutierrez2025hipporag,rasmussen2025zeptemporalknowledgegraph}. A-MEM evolves links among memories, while MAGMA coordinates multiple relational graph views \citep{xu2025amemagenticmemoryllm,jiang2026magma}.

Hierarchical selection and guided exploration offer closer retrieval comparisons. Mnemis combines similarity search with global selection over a hierarchical graph \citep{tang2026mnemis}; MRAgent reconstructs memories through LLM-guided exploration of cue--tag--content associations \citep{ji2026memoryreconstructed}. TagGraph's evaluated query path matches direct tag-to-note memberships, applies gated recovery, and scores the resulting notes. Its stored tag--topic--file graph describes the representation; explicit controls assess whether hierarchy contributes beyond the available tag vocabulary.

We build on the 5W source-note representation in our earlier TagGraph study of localized traversal and graph diffusion \citep{chen2026taggraph}. Here, we examine stage-wise admission, ranking, and packing through matched retrieval/QA and representation controls. Shared-memory sparse and dense baselines isolate retrieval contributions from memory construction \citep{robertson2009bm25,lewis2021retrievalaugmentedgenerationknowledgeintensivenlp}.

\paragraph{Evaluation of agent memory.}

Answer accuracy and evidence diagnostics address complementary evaluation questions. LongMemEval, LoCoMo, and ATANT provide different history structures and evidence annotations \citep{wu2025longmemevalbenchmarkingchatassistants,maharana2024evaluatinglongtermconversationalmemory,tanguturi2026atantevaluationframeworkai}. RAW-RAG also examines evidence coverage and utilization \citep{bao2026rawrag}. We combine matched answering on S-cleaned with admission, ranking, and context-budget measurements to locate evidence losses. Section~\ref{sec:experiment-datasets} defines the benchmark-specific populations and protocols.

\section{Methodology}
\label{sec:methodology}

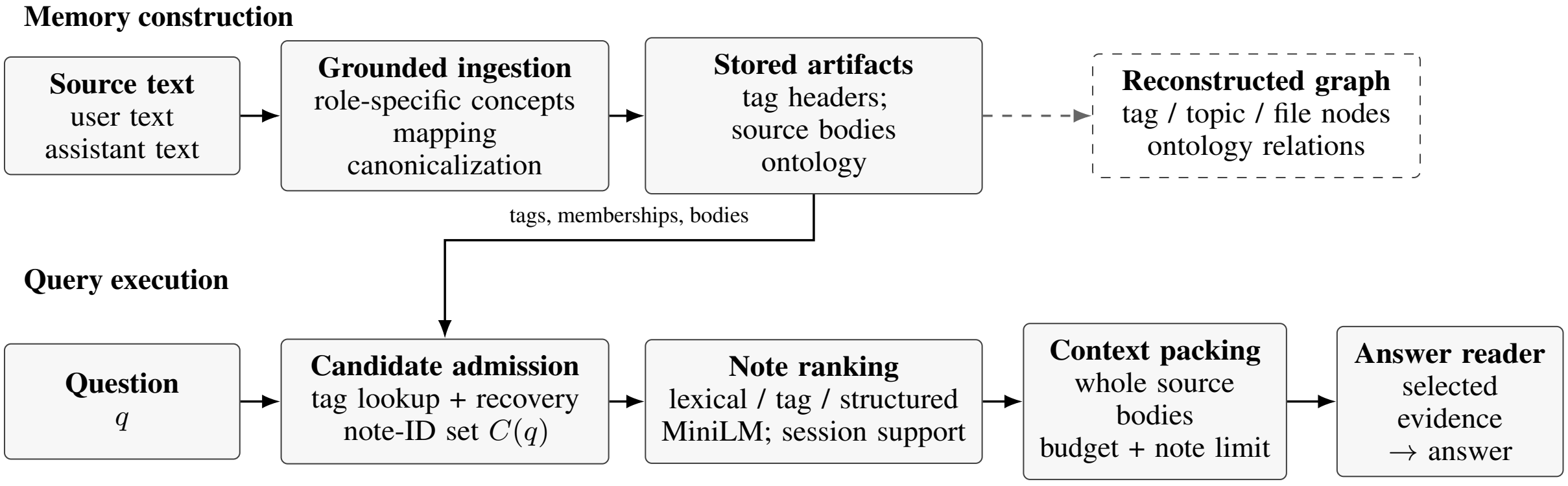
\begin{figure*}[tp]
\centering
\begin{adjustbox}{max width=\textwidth}
\begin{tikzpicture}[
  block/.style={draw=black!75,rounded corners=2pt,fill=black!3,
    align=center,font=\footnotesize,inner sep=5pt,minimum height=1.25cm},
  flow/.style={-{Latex[length=2mm]},line width=0.7pt},
  representation/.style={flow,dashed,draw=black!60}
]
\node[anchor=west,font=\bfseries\small] at (-1.2,4.05) {Memory construction};
\node[block,text width=2.2cm] (source) at (0,3.0)
  {\textbf{Source text}\\user text\\assistant text};
\node[block,text width=3.2cm] (ingestion) at (3.5,3.0)
  {\textbf{Grounded ingestion}\\role-specific concepts\\mapping\\canonicalization};
\node[block,text width=3.3cm] (store) at (7.5,3.0)
  {\textbf{Stored artifacts}\\tag headers; source bodies\\ontology};
\node[block,dashed,fill=white,text width=3.2cm] (graph) at (12.3,3.0)
  {\textbf{Reconstructed graph}\\tag / topic / file nodes\\ontology relations};
\draw[flow] (source) -- (ingestion);
\draw[flow] (ingestion) -- (store);
\draw[representation] (store) -- (graph);

\node[anchor=west,font=\bfseries\small] at (-1.2,1.2) {Query execution};
\node[block,text width=2.2cm] (query) at (0,-0.1)
  {\textbf{Question}\\$q$};
\node[block,text width=3.2cm] (admission) at (3.5,-0.1)
  {\textbf{Candidate admission}\\tag lookup + recovery\\note-ID set $C(q)$};
\node[block,text width=3.3cm] (ranking) at (7.5,-0.1)
  {\textbf{Note ranking}\\lexical / tag / structured\\MiniLM; session support};
\node[block,text width=2.5cm] (packing) at (11.2,-0.1)
  {\textbf{Context packing}\\whole source bodies\\budget + note limit};
\node[block,text width=2.1cm] (reader) at (14.4,-0.1)
  {\textbf{Answer reader}\\selected evidence\\$\rightarrow$ answer};
\draw[flow] (query) -- (admission);
\draw[flow] (admission) -- (ranking);
\draw[flow] (ranking) -- (packing);
\draw[flow] (packing) -- (reader);
\draw[flow] (store.south) -- (7.5,1.65) --
  node[above,font=\scriptsize] {tags, memberships, bodies} (3.5,1.65) -- (admission.north);
\end{tikzpicture}
\end{adjustbox}
\caption{TagGraph's stored representation and evaluated execution path. Solid arrows trace construction and query processing; the dashed branch shows the reconstructible graph, whose edges are not traversed by the selected QA pipeline. Admission uses direct header memberships and recovery rules. Ranking reads stored tags and bodies, and packing supplies complete source bodies to the reader. The diagram is schematic; candidate and packing settings are specified in the text.}
\label{fig:pipeline-overview}
\end{figure*}

TagGraph connects a generated concept index to preserved interaction bodies, then separates candidate admission, ranking, and context packing (Figure~\ref{fig:pipeline-overview}). Ingestion writes Markdown notes with canonical tags and an ontology for each history. The tags identify concepts through which a question can reach source notes; the bodies retain the evidence available to the answer reader. These stored artifacts also define a reconstructible tag--topic--file graph.

Saved stage outputs link source notes to admission, ranking, and packing decisions. Retrieval uses deterministic rules and local embeddings; the generative reader follows evidence selection.

\subsection{Grounded memory ingestion}
\label{sec:method-ingestion}

Each benchmark-native interaction becomes a source-linked Markdown note: a user--assistant pair when available, otherwise a single attributed entry. Canonical 5W+Extra tags form its header; its body preserves the benchmark-rendered source text rather than a generated summary.

\textbf{(1) User extraction} and \textbf{(2) Assistant extraction} identify concepts from their respective current texts, preserving role attribution. Candidates contain a normalized description, semantic type, 5W+Extra category, and evidence. Earlier context may resolve references, but support must occur in the designated current source. A deterministic backstop adds typed values, such as dates and quantities, only from evidence already selected by extraction.

\textbf{(3) Hierarchical mapping} assigns categorized, typed candidates paths such as \path{technology/programming_languages/python}, with existing ontology paths as alternatives. \textbf{(4) Canonicalization} reuses an existing tag or retains the proposed path. It is instructed to group equivalent concepts while preserving distinct meanings. Mapping and partition checks require each supplied candidate ID exactly once. Categorized paths form the note header and extend the ontology when needed.

Deterministic checks enforce grounding, schema validity, and candidate coverage; they do not independently validate semantic judgments. Targeted repair, caching, and inapplicable stages mean that four logical stages need not entail four API calls. Appendix~\ref{app:ingestion-details} specifies validation, repair, and post-processing; Appendix~\ref{app:prompt} provides prompt excerpts and schemas.

\subsection{Structured index and memory graph}
\label{sec:method-graph}

The index stores categorized tag paths and a per-history ontology of canonical paths and parent--child relations. Path components supply specific and broader retrieval labels. Facets are retained separately, allowing one path under different categories; Extra adds labels alongside the five W categories.

The artifacts define tag, topic, and file nodes. Files represent notes; topics group notes by their encoded Who, What, When, Where, and Why combination. Tags connect to topics, which connect to files. Extra can supply tag--topic edges and file metadata but does not define topic IDs. Figure~\ref{fig:pipeline-overview} distinguishes this reconstructible graph from the executed retrieval path.

The evaluated filter reaches notes through direct memberships compiled from their tag headers. Let $P(m)$ be the set of facet--path pairs attached to note $m$. For facet $f$ and path $p$, its exact membership is
\[
 I(f,p)=\{m:(f,p)\in P(m)\}.
\]
The index also maps path prefixes to notes carrying descendant paths, distinct from exact attachment. Selected matching returns note IDs through these memberships without walking ontology or topic-similarity edges. Representation controls test path vocabulary and structure. Appendix~\ref{app:index-details} gives construction, identifiers, aliases, and membership rules.

\subsection{Candidate filtering and recovery}
\label{sec:method-retrieval}

For question $q$, candidate channels contain note IDs: lexical tag matches $L(q)$, dense tag matches $D_\tau(q)$ at threshold $\tau$, normalized body-overlap matches $B(q)$, and notes carrying query-indicated five-W facets $F(q)$. Recovery supplements tag matches; session support operates later in ranking.

Lexical matching expands normalized query terms with bounded WordNet synonyms and reaches notes through matching faceted paths or prefixes. Dense matching uses MiniLM to encode the original question and each faceted path component, such as \texttt{what: python}. An attached path takes its maximum component cosine; notes with any path reaching $\tau$ enter $D_\tau(q)$.

$B(q)$ requires at least one normalized query-term match in the source body, excluding headers. $F(q)$ contains notes with nonempty tags in facets inferred from explicit cues, such as Who or Where. Facet fallback returns $G(q)=F(q)$ only if both $L(q)$ and $B(q)$ are empty, otherwise $\emptyset$; dense matches do not suppress it. The base pool is
\begin{equation}
A_\tau(q)=L(q)\cup D_\tau(q)\cup G(q).
\end{equation}
The body-overlap set controls this gate and supplies the additional Qwen recovery step below; it is not automatically unioned into the base pool.

Gemma returns $C_{\mathrm G}(q)=A_{0.10}(q)$. Qwen scores $B(q)\setminus A_{0.15}(q)$ by question--body cosine; $R_{96}(q)$ contains up to 96 such notes with strictly positive cosine. Qwen returns
\begin{equation}
C_{\mathrm Q}(q)=A_{0.15}(q)\cup R_{96}(q).
\end{equation}
The bound applies to extra fringe notes, not to the complete candidate pool. The body encoder uses its fixed prefix window; full-body chunkmax remains a separate baseline.

The filter returns unordered note IDs without consulting gold evidence; selection history is stated in Section~\ref{sec:experiment-selection}. Admission controls use tag-only $T_\tau=L\cup D_\tau$, body-only $B$, their union/intersection, or all notes, retaining the ranker in Section~\ref{sec:method-ranking}. Provenance tiering adds no active priority. Appendix~\ref{app:candidate-details} specifies normalization, lexical limits, facet inference, score boundaries, and export rules.

\subsection{Note ranking and context packing}
\label{sec:method-ranking}

Ranking prioritizes the admitted evidence by combining lexical and structured relevance with semantic similarity. A subsequent session prior supports notes that share a source session with a strongly matching candidate. The ranker scores individual notes in $C(q)$ without forcing them into admission-provenance tiers. Both selected S-cleaned configurations use the same scoring weights below.

The deterministic channel weights body lexical features at 25\%, tag features at 25\%, and structured features at 50\%. These groups measure lexical coverage and relevance, tag coverage/specificity/facet agreement, and entity/date/status agreement, proximity, and update-sensitive recency, respectively. Document frequencies and timestamp ordering use the full history store. Each nonnegative signal is divided by its candidate-pool maximum; the weighted sum is min--max normalized over $C(q)$ to obtain $S_d(m)$.

The semantic channel measures similarity to the combined tag and body representation. It embeds the original question and each note's sorted tag paths followed by its source body, using \texttt{all-MiniLM-L6-v2} with normalized embeddings and its 256-wordpiece input window. Tag paths and body share this window; the native encoder does not chunk the full body. Min--max normalization of question--note cosine over $C(q)$ gives $S_s(m)$. Equal fusion yields the base score
\begin{equation}
S_b(m)=0.5S_d(m)+0.5S_s(m).
\end{equation}
For source session $s(m)$, the final score is
\begin{equation}
S(m)=0.7S_b(m)+0.3\max_{\substack{m'\in C(q)\\s(m')=s(m)}}S_b(m').
\end{equation}
Session support uses only admitted notes and adds none. Notes sort by decreasing $S(m)$, breaking ties by note ID. Admission changes require rescoring, including candidate-dependent normalization and session maxima. Controls retain the features and weights. The score uses tag content and path specificity, with no graph-walk, topology, or admission-tier term.

We pack complete source bodies. For matched retrieval curves, we scan the ranking at budgets of 2,048, 4,096, and 8,192 \texttt{o200k\_base} body tokens, with no note-count cap. A note exceeding the remaining allowance is skipped, and scanning continues to later notes. Native and matched QA instead accept at most 12 notes under a 16,384-body-token safety ceiling. These limits are uniform across question types; actual packed length depends on the note bodies. Generated tag headers are removed from reader evidence. Selected notes are presented chronologically with their retrieval ranks, recorded dates, and source-session fields, keeping retrieval order distinct from reader presentation. Body-token counts exclude this prompt framing.

Appendix~\ref{app:ranking-packing-details} gives the exact feature weights and formulas, constant-score handling, model snapshot, packing edge cases, and reader contract. These are the frozen S-cleaned settings; historical and cross-benchmark runs retain their recorded configurations, including separately labeled legacy token metrics.

\section{Experimental setup}
\label{sec:experimental-setup}

\subsection{Benchmarks and evaluated data}
\label{sec:experiment-datasets}
LongMemEval-S-cleaned supplies typed multi-session questions \citep{wu2025longmemevalbenchmarkingchatassistants}; Table~\ref{tab:evaluation-populations} identifies evaluated subsets and roles. Qwen/Gemma name ingestion conditions, not readers. Within each, comparisons fix note bytes, question IDs, and evidence mappings. Provisional Gemma uses a parent corpus of 487 complete cases, excluding later recoveries; this completion count differs from evaluated-question counts.

\begin{table}[t]
\centering\small
\setlength{\tabcolsep}{3pt}
\begin{tabular}{lrl}
\toprule
Benchmark / ingestion & Questions & Primary comparison \\
\midrule
S-cleaned / Qwen & 325 & Retrieval + QA \\
S-cleaned / Gemma & 318 & Retrieval \\
LoCoMo / each & 893 & Retrieval \\
ATANT / each & 1,306 & Recovery policies \\
\bottomrule
\end{tabular}
\caption{Matched evaluation populations. LoCoMo/ATANT counts are per ingestion condition. Gemma is provisional; its saved native QA reference is separately reported, while matched baseline QA uses Qwen.}
\label{tab:evaluation-populations}
\end{table}

LoCoMo provides turn-annotated retrieval evidence from five conversations per condition \citep{maharana2024evaluatinglongtermconversationalmemory}. ATANT uses expected-answer markers rather than source-turn labels, with 179 matched stories per condition \citep{tanguturi2026atantevaluationframeworkai}. Each retains its recorded filter/scorer profile and exceptions (Appendix~\ref{app:evaluation-details}).

We check source availability before attributing losses to retrieval: preserved bodies make this a corpus-completeness prerequisite, not a tag-quality test. Full-500, oracle-input, and compatibility runs remain separate diagnostics. Appendix~\ref{app:evaluation-details} records corpus identities, exclusions, question manifests, and diagnostic populations.

\subsection{Comparisons and experimental questions}
\label{sec:experiment-sequence}
The primary comparison asks whether TagGraph delivers evidence and supports answering better than conventional retrieval over the same memories. BM25, MiniLM dense retrieval, and their hybrid search all stored notes. Body-only versus literal tag-plus-body indexing tests the usefulness of generated tags within each retriever. Matched QA compares TagGraph with the three tag-plus-body baselines on the Qwen-ingested population under one reader, judge, prompt, and packing contract. These controls isolate retrieval within a shared representation; comparisons between complete memory systems can additionally vary memory construction.

Candidate-policy controls replace admission while retaining the tag-aware scorer and recomputing its pool-dependent quantities (Sections~\ref{sec:method-retrieval}--\ref{sec:method-ranking}). Body-only admission changes membership; body-only baseline indexing removes tags from retrieval input. Ranking all notes tests candidate exclusion, while matched-count baseline cuts compare retention at the native pool size. ATANT gate panels test broader recovery.

Representation controls distinguish tag vocabulary from structure. Flat admission preserves vocabulary without parent/child relations; leaf-only also removes ancestors. Both retain the native full-path ranker. Fixed-pool ranking controls vary grouping, depth, and ancestors; ancestor contrasts disable depth in every arm, using full paths without depth as reference. Facet controls alter tag channels in admission and ranking, preserving bodies and dates. Profiles are in Appendix~\ref{app:evaluation-details}.

\subsection{Metrics and resource budgets}
\label{sec:experiment-metrics}
Complete-evidence delivery requires all mapped support: Candidate Every tests admission, Every@12 tests the first 12 ranked notes, and Every@$B$ tests whole-body packing at $B\in\{2048,4096,8192\}$ body tokens. Budgeted retrieval has no note-count cap and can exceed top-12 completeness. Any-gold and evidence recall measure partial retention; MRR@20 measures first-support ordering. ATANT completeness uses answer markers rather than exact-source labels.

QA accuracy is the fraction accepted by the task-specific binary judge under the shared packing contract (Section~\ref{sec:method-ranking}). Mean body-token counts measure actual delivery, excluding headers, prompt framing, and output; reader input/output counts include requests/completions but exclude ingestion, embeddings, and judging. Retrieval curves measure evidence completeness, not QA. Candidate counts and retained body-token fractions measure volume, not latency or total cost. Legacy proxy and clipped-boundary metrics remain separately labeled.

\subsection{Selection and uncertainty}
\label{sec:experiment-selection}
Ranker development uses a deterministic history-grouped partition, keeping all questions from a case together. The matched comparisons retain the saved ranker-evaluation IDs and fixed settings; their outcomes do not select a replacement pipeline. Upstream filter selection was not fully independent: some ranker-evaluation questions had entered an earlier filter-development partition, and the top-96 body-recovery decision had evaluation exposure. Reported comparisons therefore condition on this selection history. Exact partition construction and configuration provenance are in Appendix~\ref{app:evaluation-details}.

We report paired 95\% percentile intervals from 10,000 bootstrap resamples. S-cleaned resamples cases; LoCoMo and ATANT resample entire conversations or stories with their nested questions. Intervals condition on the saved corpora, settings, and generated answers, omitting extraction, configuration-selection, and repeated-generation variation. Ablation intervals are marginal rather than multiplicity-adjusted. Per-type and common-question analyses are descriptive sensitivity checks; LoCoMo's five independent conversations limit conversation-level generalization.

\subsection{Implementation and reproducibility}
\label{sec:experiment-implementation}
Baseline scoring is fixed across body-only and tag-plus-body representations. BM25 searches all notes; MiniLM dense retrieval uses the same model snapshot as TagGraph and takes maximum cosine over overlapping body windows, adding independent header windows for tag-plus-body indexing. Hybrid sums equal-channel reciprocal ranks. Prefix truncation is a separate diagnostic. Exact parameters are in Appendix~\ref{app:evaluation-details}; TagGraph follows Section~\ref{sec:methodology}.

Matched Qwen QA shares \texttt{gpt-4.1-mini} answering and \texttt{gpt-4o-2024-08-06} binary judging at temperature zero, reusing saved TagGraph answers. All retrievers deliver bodies without generated headers in the same dated presentation. Appendix~\ref{app:evaluation-details} records identities, corpus/profile references, verification scope, and artifacts; Appendix~\ref{app:ranking-packing-details} gives the reader contract and output allowances. Recorded identifiers do not make hosted serving checkpoints immutable.

Project resources: \href{https://github.com/YuShuRChen/mem_retrieval}{code} and \href{https://huggingface.co/datasets/TGMR/four_pass_ingestion}{ingested memories}.

\section{Results}
\label{sec:results}

\subsection{Overall retrieval and QA performance}
\label{sec:results-overall}
TagGraph improves complete-evidence retrieval over the tested conventional retrievers on fixed S-cleaned memories (Table~\ref{tab:primary-overall}). Against tag-plus-body hybrid, Every@12 gains 5.23 percentage points for Qwen (95\% CI [2.46, 8.31]) and 5.35 for Gemma ([2.52, 8.18]). Appendix~\ref{app:frozen-results} gives body-only, prefix, and full-body baseline conditions.

\begin{table*}[tp]
\centering\small
\setlength{\tabcolsep}{5pt}
\begin{adjustbox}{max width=\textwidth}
\begin{tabular}{lrrrrr}
\toprule
Method & Qwen Every@12 & Gemma Every@12 & Qwen correct & Qwen QA & Qwen body tokens \\
\midrule
TagGraph & 89.23\% & 90.25\% & 275/325 & 84.62\% & 5908.20 \\
BM25 tags+body & 78.77\% & 78.62\% & 249/325 & 76.62\% & 5756.44 \\
Dense tags+body chunks & 76.92\% & 77.67\% & 242/325 & 74.46\% & 5837.54 \\
Hybrid tags+body & 84.00\% & 84.91\% & 266/325 & 81.85\% & 6017.40 \\
\bottomrule
\end{tabular}
\end{adjustbox}
\caption{Matched S-cleaned results: Qwen $n=325$, provisional Gemma $n=318$. Baselines search the same notes using tags+body. Every@12 is retrieval completeness; QA uses one shared reader/judge and up to 12 whole bodies within 16,384 body tokens. Body tokens are actual means; Gemma baseline QA is not part of this comparison.}\label{tab:primary-overall}
\end{table*}

Matched Qwen QA favors TagGraph over BM25 and dense retrieval: paired differences have 95\% intervals [4.62, 11.69] and [5.85, 14.46] percentage points. The hybrid interval [-0.31, 5.85] includes zero. Table~\ref{tab:primary-overall} gives accuracies and actual mean source-body lengths of 5.8--6.0K tokens under shared top-12/16,384-body-token packing.

Under separate LoCoMo profiles, TagGraph reaches Every@12 of 75.36\% for Qwen and 75.48\% for Gemma, versus tag-plus-body hybrid at 66.63\% and 67.19\%. Conversation-clustered difference intervals are [7.01, 10.21] and [7.48, 9.10] points across five conversations. These results concern retrieval; matched QA remains on S-cleaned.

For broader full-system context, our development-inclusive full-500 Qwen run reaches 85.40\% QA with 5,896.93 mean source-body tokens. With GPT-4.1-mini answering, Mnemis reports 91.60\%, LycheeMemory V2 92.20\%, and RAW-RAG 87.53\% with text-embedding-3-small \citep{tang2026mnemis,li2026lycheememory,bao2026rawrag}. These source-attributed results vary system protocols; Appendix~\ref{app:published-context} records settings, judges, and tokens. The paired 325-question study isolates retrieval over fixed memories.

\subsection{Tag content in conventional retrieval}
\label{sec:results-query-tag}
Generated tag content improves conventional retrieval over the preserved source bodies. Within each retriever, the comparison changes body-only indexing to literal tags+body while retaining the source notes and questions. Adding headers to hybrid raises Every@12 from 81.23\% to 84.00\% for Qwen and from 81.45\% to 84.91\% for Gemma. The paired differences are 2.77 points (95\% CI [0.62, 4.92]) and 3.46 points ([1.26, 5.97]). Per-note body-token counts remain unchanged, and the improvement does not require a graph traversal.

Adding tags also improves BM25 and full-body dense chunkmax on both stores; the Qwen dense-prefix arm has no aggregate Every@12 gain. The benefit therefore depends on encoding. Appendix~\ref{app:frozen-results} gives the full contrasts.

\subsection{Candidate fusion and recovery}
\label{sec:results-fusion}
Tag admission preserves evidence missed by lexical body overlap while admitting more notes. The controls use the channel sets in Section~\ref{sec:method-retrieval}; body-only admits notes sharing a normalized query term, excluding headers. It changes the pool under the retained ranker, whereas BM25 and dense baselines search the full store.

Body-only and intersection admission lose complete evidence on 16 questions per corpus, including four with no annotated support. Selected pools preserve all annotated evidence with more candidates (Table~\ref{tab:primary-candidate-delivery}).

\begin{table*}[tp]
\centering\small
\setlength{\tabcolsep}{5pt}
\begin{adjustbox}{max width=\textwidth}
\begin{tabular}{lrrrrrr}
\toprule
 & \multicolumn{3}{c}{Qwen ($n=325$)} & \multicolumn{3}{c}{Gemma ($n=318$)} \\
\cmidrule(lr){2-4}\cmidrule(lr){5-7}
Pool & Mean notes & Cand. Every & Every@12 & Mean notes & Cand. Every & Every@12 \\
\midrule
Selected & 180.44 & 100.00\% & 89.23\% & 206.85 & 100.00\% & 90.25\% \\
Tag only & 171.78 & 100.00\% & 89.23\% & 206.85 & 100.00\% & 90.25\% \\
Body only & 111.41 & 95.08\% & 89.23\% & 111.16 & 94.97\% & 89.31\% \\
Union & 194.76 & 100.00\% & 89.23\% & 220.16 & 100.00\% & 89.94\% \\
Intersection & 88.43 & 95.08\% & 89.23\% & 97.85 & 94.97\% & 89.62\% \\
All notes & 248.49 & 100.00\% & 89.23\% & 248.46 & 100.00\% & 89.94\% \\
\bottomrule
\end{tabular}
\end{adjustbox}
\caption{Candidate admission and final retrieval under the same frozen scoring procedure. Cand. Every is the percentage retaining all mapped evidence before ranking; Every@12 is completeness after ranking. Each alternative pool is rescored, including its normalization and session maxima. Body-only names lexical admission; tag-derived scoring remains active. Simple provenance tiering equals union under the selected zero provenance weights; full matrices are in Appendix~\ref{app:frozen-results}.}\label{tab:primary-candidate-delivery}
\end{table*}

Final retrieval is less sensitive to these pool changes than candidate completeness. Across all tested Qwen policies, the same 290/325 questions succeed at top-12. The questions losing complete evidence under body-only admission already fail at the selected policy's top-12 cutoff, so these earlier losses do not change the final success set. Gemma ranges from 284 to 287 successes; ranking all notes gives 286/318, versus 287/318 for the selected pool. Its paired body-only and intersection Every@12 contrasts with the selected pool include zero.

This stability is conditional on tag-aware rescoring, including pool-dependent normalization and session support. Zero provenance-priority weights make simple tiering identical to union in membership and order. The all-notes result supports a substantial scoring role without establishing equivalence between admission policies.

At each question's native candidate count, tag-plus-body hybrid retains complete evidence on 99.69\% of Qwen and 100\% of Gemma questions, versus selected 100\% for both. Broad retention therefore does not explain the final hybrid gap; matched count implies neither matched token volume nor runtime.

\begingroup\clubpenalty=10000
ATANT shows a gate-dependent coverage tradeoff. Opening the historical lexical gate raises marker Every@12 substantially; opening the later selected gate adds only two Qwen and one Gemma successes among 1,306 questions. All notes fit 2K here. Appendix~\ref{app:frozen-results} gives both gate panels and scorer profiles; these findings do not identify a universally optimal gate.
\par\endgroup

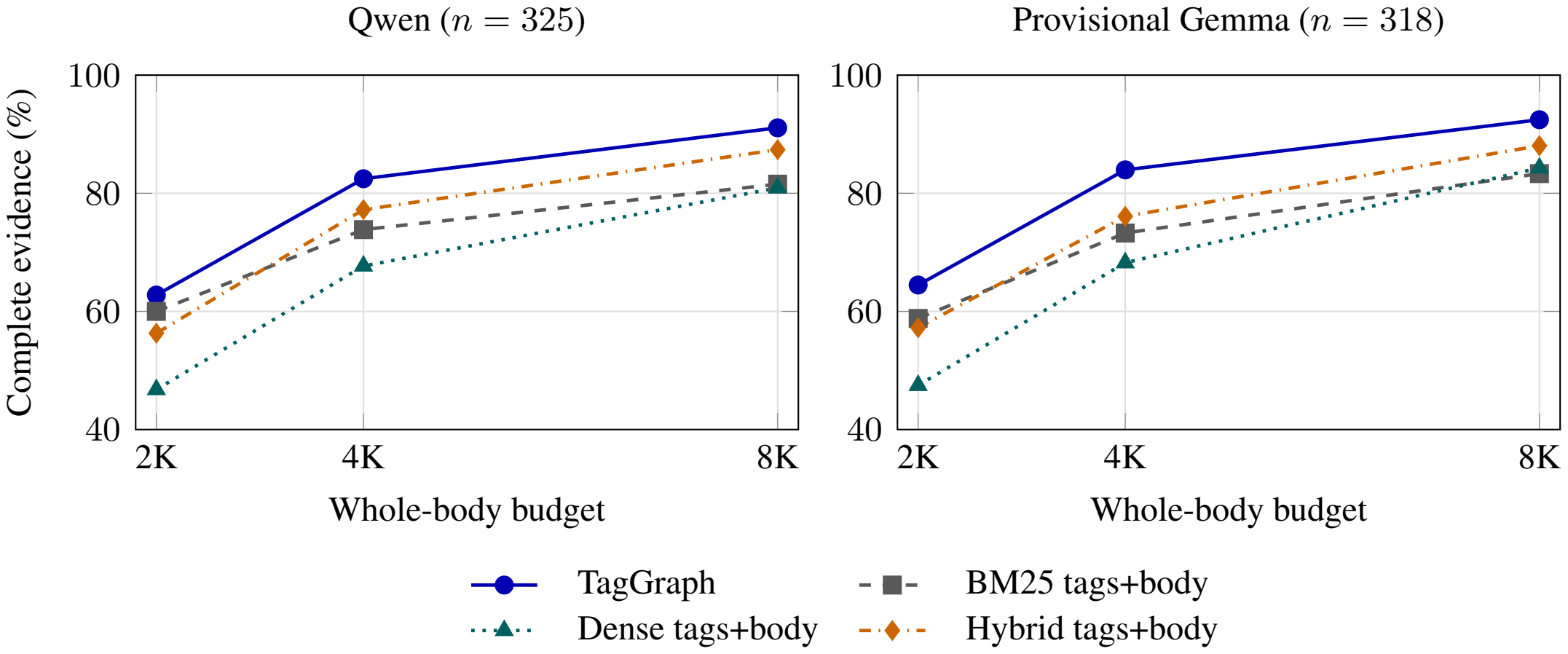
\begin{figure*}[!t]
\centering
\begin{adjustbox}{max width=\textwidth}
\begin{tikzpicture}
\begin{groupplot}[group style={group size=2 by 1,horizontal sep=0.9cm},
width=7.6cm,height=4.8cm,xmin=1.8,xmax=8.2,ymin=40,ymax=100,
xtick={2,4,8},xticklabels={2K,4K,8K},ytick={40,60,80,100},
grid=major,grid style={black!12},
tick label style={font=\footnotesize},title style={font=\small},
label style={font=\footnotesize},xlabel={Whole-body budget},
ylabel={Complete evidence (\%)},
legend style={font=\footnotesize,draw=none,legend cell align=left,column sep=8pt},
legend columns=2]
\nextgroupplot[title={Qwen ($n=325$)},legend to name=budget-legend]
\addplot+[blue!70!black,solid,mark=*,mark options={solid,fill=blue!70!black,draw=blue!70!black},line width=0.9pt,mark size=2pt] coordinates {(2,62.77) (4,82.46) (8,91.08)};
\addlegendentry{TagGraph}
\addplot+[black!65,dashed,mark=square*,mark options={solid,fill=black!65,draw=black!65},line width=0.9pt,mark size=2pt] coordinates {(2,60.00) (4,73.85) (8,81.54)};
\addlegendentry{BM25 tags+body}
\addplot+[teal!75!black,dotted,mark=triangle*,mark options={solid,fill=teal!75!black,draw=teal!75!black},line width=0.9pt,mark size=2pt] coordinates {(2,46.77) (4,67.69) (8,80.92)};
\addlegendentry{Dense tags+body}
\addplot+[orange!80!black,dashdotted,mark=diamond*,mark options={solid,fill=orange!80!black,draw=orange!80!black},line width=0.9pt,mark size=2pt] coordinates {(2,56.31) (4,77.23) (8,87.38)};
\addlegendentry{Hybrid tags+body}
\nextgroupplot[title={Provisional Gemma ($n=318$)},ylabel={}]
\addplot+[blue!70!black,solid,mark=*,mark options={solid,fill=blue!70!black,draw=blue!70!black},line width=0.9pt,mark size=2pt] coordinates {(2,64.47) (4,83.96) (8,92.45)};
\addplot+[black!65,dashed,mark=square*,mark options={solid,fill=black!65,draw=black!65},line width=0.9pt,mark size=2pt] coordinates {(2,58.81) (4,73.27) (8,83.33)};
\addplot+[teal!75!black,dotted,mark=triangle*,mark options={solid,fill=teal!75!black,draw=teal!75!black},line width=0.9pt,mark size=2pt] coordinates {(2,47.48) (4,68.24) (8,84.28)};
\addplot+[orange!80!black,dashdotted,mark=diamond*,mark options={solid,fill=orange!80!black,draw=orange!80!black},line width=0.9pt,mark size=2pt] coordinates {(2,57.23) (4,76.10) (8,88.05)};
\end{groupplot}
\path (group c1r1.south west) -- node[midway,below=1.0cm]
{\pgfplotslegendfromname{budget-legend}} (group c2r1.south east);
\end{tikzpicture}
\end{adjustbox}
\caption{Complete-evidence retrieval at whole-body context budgets on Qwen ($n=325$) and provisional Gemma ($n=318$) S-cleaned memories. Baselines search tags+body. Points are saved estimates at 2,048, 4,096, and 8,192 body tokens (K = 1,024); connecting lines guide the eye. These curves measure retrieval completeness, not QA accuracy. The QA comparison instead uses up to 12 complete bodies within 16,384 body tokens.}
\label{fig:context-budget}
\end{figure*}

\subsection{Hierarchy and representation}
\label{sec:results-hierarchy}
Vocabulary-preserving flattening reproduces the selected candidate sets and retrieval metrics across the 325 Qwen and 318 Gemma query instances (Table~\ref{tab:primary-representation-controls}). For example, the What path \path{activity/outdoor/hiking} becomes independent labels \texttt{activity}, \texttt{outdoor}, and \texttt{hiking}, each retaining its facet; leaf-only keeps just \texttt{hiking}. Because the native filter matches components independently, flat admission preserves its matching strings, thresholds, and recovery without parent/child relationships.

Leaf-only admission reduces candidate counts and also removes ancestor vocabulary, while the unchanged native ranker isolates the pool intervention (Table~\ref{tab:primary-representation-controls}; full counts in Appendix~\ref{app:frozen-results}).

\begin{table*}[tp]
\centering\small
\setlength{\tabcolsep}{5pt}
\begin{adjustbox}{max width=\textwidth}
\begin{tabular}{llrrrr}
\toprule
 & & \multicolumn{2}{c}{Qwen ($n=325$)} & \multicolumn{2}{c}{Gemma ($n=318$)} \\
\cmidrule(lr){3-4}\cmidrule(lr){5-6}
Stage & Condition & Every@12 & Every@2K & Every@12 & Every@2K \\
\midrule
Admission & Selected & 89.23\% & 62.77\% & 90.25\% & 64.47\% \\
Admission & Flat vocabulary & 89.23\% & 62.77\% & 90.25\% & 64.47\% \\
Admission & Leaf only & 89.23\% & 63.08\% & 89.31\% & 64.47\% \\
Ranking & Full paths; no depth & 88.92\% & 63.69\% & 89.94\% & 64.15\% \\
Ranking & Parent+leaf; no depth & 88.00\% & 61.85\% & 88.05\% & 62.89\% \\
Ranking & Leaf only; no depth & 87.38\% & 59.38\% & 86.79\% & 60.06\% \\
\bottomrule
\end{tabular}
\end{adjustbox}
\caption{Representation controls with distinct intervention scopes. Admission rows retain the native ranker; flat vocabulary preserves matching labels, while leaf-only removes ancestor vocabulary. Ranking rows fix the native pool and disable depth in every arm, so full paths without depth is their reference. Leaf inputs also change encoder-window allocation. Values are retrieval completeness, not QA.}\label{tab:primary-representation-controls}
\end{table*}

Ancestor vocabulary has conditional ranking value on fixed candidates. The ranking rows retain the native pool and disable depth in every arm: full paths, parent-plus-leaf, and leaf-only. Full paths without depth therefore provide the reference, distinct from the selected depth-retaining scorer. Relative to leaf-only, full paths improve Every@12 by 1.54 points for Qwen (95\% CI [-0.62, 3.69]) and 3.14 points for Gemma ([1.26, 5.35]); both 2K intervals favor full paths. Removing ancestors changes lexical context and encoder-window allocation together, so the comparison does not isolate a graph-edge effect.

Facet contributions are uneven: removing What lowers Gemma Every@12 from 90.25\% to 75.79\%, whereas other removals have smaller or mixed effects. What is the strongest displayed dependency, especially for Gemma; full What-only and leave-one-out matrices are in Appendix~\ref{app:frozen-results}.

\begingroup\widowpenalty=10000
Most reconstructed topics contain one note, although individual tags can reach many notes. This is a property of five-W combination grouping, not singleton tag labels. Appendix~\ref{app:frozen-results} gives facet, grouping/depth, and graph statistics. The evidence bounds claims about hierarchical relationships and schema optimality.
\par\endgroup

\subsection{Ranking and context packing}
\label{sec:results-ranking}
Whole-body limits materially affect complete-evidence delivery (Figure~\ref{fig:context-budget}). TagGraph's Every@2K is 62.77\% for Qwen and 64.47\% for Gemma, rising to 91.08\% and 92.45\% at 8K. Its point estimates exceed the displayed tag-plus-body baselines at every budget. These curves apply the whole-body packing rule in Section~\ref{sec:method-ranking}.

Matched Qwen QA evaluates a different delivery contract: top-12 answering under the 16,384-body-token ceiling. It averages 5,908 body tokens and retains the first 12 ranking IDs on every native reference question. The curves measure retrieval completeness.

\begingroup\clubpenalty=10000
A saved S-cleaned example localizes incomplete evidence delivery to packing (Appendix~\ref{app:worked-example}). Both trip notes survive admission and rank in the top five, but 2K packing omits one and 4K retains both. Its accepted QA answer uses the existing top-12 context; the 2K/4K observations concern evidence retention.
\par\endgroup

Stage diagnostics identify bottlenecks beyond this packing example. Among 30 deterministically sampled LoCoMo residuals per model, 59/60 retain all annotated evidence before ranking but fail top-12 completeness, directing investigation toward ranking and the cutoff. Historical ATANT traces instead show blocked recovery before ranking. Appendix~\ref{app:diagnostic-scope} records their profiles and post-hoc interventions; these cases localize stage losses without demonstrating a repair of the frozen QA pipeline.

\section{Discussion}
\label{sec:discussion}

Grounded tags and ordering improve evidence delivery over preserved interactions: tag augmentation helps conventional retrievers, and much of the selected scorer's performance persists on all notes. Same-memory controls separate these retrieval effects from overall pipeline performance, without isolating an ingestion-quality advantage over independently built memories. Matched Qwen QA favors TagGraph over BM25 and MiniLM; its hybrid difference remains uncertain.

Candidate preservation and final delivery require separate evaluation: similar top-12 scores can conceal earlier evidence exclusions, and smaller pools do not establish runtime gains. Vocabulary-preserving flat admission reproduces the selected results; ancestors have conditional ranking value, particularly under tight budgets. Tag-to-note connections provide an explicit retrieval index, but these findings do not establish that hierarchical relationships are necessary.

Explicit stage outputs direct investigation to the point where evidence is lost. Historical ATANT traces localize blocked recovery to admission, while most inspected LoCoMo residuals lose completeness at the ranking cutoff (Appendix~\ref{app:diagnostic-scope}). The version-matched S-cleaned trace follows source evidence through tags, admission, ranking, and packing, locating a packing loss (Appendix~\ref{app:worked-example}). These outputs identify the stage to inspect; they do not establish a causal scoring defect or demonstrate a repair of the frozen QA pipeline.

\section{Conclusion}
\label{sec:conclusion}

TagGraph connects preserved interactions to grounded faceted tags and explicit admission, ranking, and packing. Matched evaluations support retrieval performance and QA gains over the tested BM25 and MiniLM controls. Vocabulary-preserving flat admission reproduces the selected pools; ancestor context helps ranking in some conditions. Saved stage outputs distinguish candidate exclusion from ranking and packing losses.

\section*{Limitations}

Reported performance and intervals condition on the saved corpora, configurations, generated answers, and selection history. The ranker partition is held out, but earlier filter development had evaluation exposure, as detailed in Section~\ref{sec:experiment-selection}. The intervals describe variation in the saved outcomes and omit extraction, configuration-selection, and repeated-generation variation. Gemma remains a provisional corpus reference, and LoCoMo contains only five independent evaluation conversations. Hosted model aliases do not establish immutable historical backends; Appendix~\ref{app:evaluation-details} records the available implementation identities. These conditions constrain independent generalization and the precision of small differences between systems.

Evidence annotations and extraction checks provide incomplete validation of memory content. Exact-source metrics can penalize answer-equivalent unannotated notes, while ATANT uses answer markers rather than source-turn annotations. Semantic failure labels are provisional single-assistant interpretations, without independent human annotation. Tag and schema correctness also lack independent human validation. Both ingestion models share one schema and prompt family, so their comparison does not establish transfer to arbitrary memory representations. Some representation controls change vocabulary or serialization, so their effects cannot be attributed to graph relationships alone.

\section*{Acknowledgments}

Generative AI assistants were used during manuscript preparation to help revise wording, organize text, and debug \LaTeX. The authors reviewed and verified the resulting prose, analyses, and presentation; all scientific claims, experimental decisions, and conclusions remain the authors' responsibility.


\bibliography{content/references}

\appendix
\section{Ingestion validation, recovery, and provenance}
\label{app:ingestion-details}

\subsection{Source units and stored evidence}
The note body preserves the benchmark-rendered interaction independently of the generated tag header. LongMemEval interactions retain their recorded user and assistant roles; single-speaker entries remain attributed to their source. LoCoMo rendering can include the dataset-supplied image caption alongside the speaker text. Role headings, separators, and caption formatting are part of this rendering, so preservation refers to the rendered source rather than byte identity to an untouched export. The four logical stages in Section~\ref{sec:method-ingestion} construct the index; they do not generate a replacement summary.

\subsection{Evidence grounding and targeted repair}
Grounding checks require support in the designated current source. The matcher first seeks a literal contiguous occurrence, then permits specified display-equivalent or token normalization, including whitespace, Markdown escaping, Unicode normalization, and supported blank-placeholder forms. An accepted match records an actual source span and its canonical text. A raw model quote therefore need not be byte-identical to that span. Evidence found only in previous context or the wrong speaker's text is diagnosed separately; disjoint fragments cannot be accepted merely by treating an omission ellipsis as a wildcard.

Validation and repair are separate operations. Deterministic checks identify malformed schemas, unsupported evidence, or invalid fields; targeted requests can correct the affected output before it is accepted. Request retries, stage validation attempts, and deferred case continuation are runtime mechanisms around the four stages. They can change the number of calls without creating additional semantic stages. A stage may also use a cached response, and absent assistant text or an empty candidate set can make later calls unnecessary.

\subsection{Evidence-gated structured facts}
The deterministic backstop supplements selected concepts with explicit typed values. It detects dates, times, durations, frequencies, counts, measurements, percentages, and monetary values, but admits a fact only when its span lies inside evidence already selected by extraction. The backstop consequently does not promote every detected number or date in the conversation. Eligible structured candidates receive fixed schema categories and retain their source provenance when merged with LLM-selected candidates. This operation supports extraction; it does not replace semantic memory selection with unrestricted pattern matching.

\subsection{Mapping and canonicalization checks}
Pass~3 maps candidate IDs to ordinary semantic paths with two to six components, such as \path{technology/programming_languages/python}. It inherits the assigned category and type rather than re-extracting or recategorizing the concept. Mapping runs in batches with a relevance-selected subset of the current ontology. Coverage and syntax checks reject missing, duplicate, unknown, or malformed mappings. Ontology ancestor nodes and preference mirrors have separate roles, so the ordinary-path range is not a universal depth bound on every stored node.

Pass~4 resolves proposed paths against supplied ontology alternatives. Lexical similarity discovers groups for inspection; it does not itself authorize a semantic merge. The model is instructed to preserve retrieval-relevant distinctions, including negation and numeric qualifiers, and can reuse an existing alternative or retain a proposed path. Partition checks require every supplied candidate ID to occur exactly once. This mechanical coverage guarantee does not independently validate the model's equivalence judgments or establish that extraction captured every useful fact.

\subsection{Post-processing and audit records}
Post-processing derives conservative surface aliases, constructs \texttt{preference/} mirrors for retained preference concepts, and records mapping and preservation diagnostics. These are supporting operations rather than additional LLM stages. Source identities connect notes to their benchmark interactions, while case manifests record prompt fingerprints, policy versions, and continuation history. Cached outputs and repairs remain distinguishable from fresh stage execution where those records are retained.

\subsection{Frozen corpus and implementation versions}
The frozen S-cleaned comparison reads the archived corpus at revision \texttt{03e2b694}; its ingestion manifests identify \path{four_pass_hierarchical_v6} and record evidence/repair policy history. Inspected manifests name \path{evidence_match_v7} and \path{pass12_repair_v8}, with continuation from earlier policies. The source reference used to preserve retrieval also contains later repair extensions, including repair-policy v10. Their presence in that checkout does not establish that the archived notes were generated under those extensions. Reproduction over frozen note bytes and fresh note generation are therefore distinct procedures; the stored manifests and note identities govern the reported corpus.

\section{Structured-index construction and implementation}
\label{app:index-details}

\subsection{Ontology paths, categories, and aliases}
Canonical ontology nodes are identified by normalized slash-separated paths. Parent--child edges connect successive prefixes; inserting a new path also creates missing ancestors. The five W categories are recorded in note headers, while unprefixed header tags supply Extra. Categories remain explicit in the evaluation index even when two categories use the same canonical path. The reconstructed memory graph identifies a tag node by its canonical path rather than by a facet--path pair.

Aliases are separate ontology nodes with alias-to-canonical edges. The resolver attaches resolved canonical targets to the memory graph and skips unresolved attachments with a warning; the source note remains stored. The frozen matching index is built from literal note-header paths and its declared normalization rules, rather than traversing the ontology's alias edges. Ontology parsing and query-time lexical expansion are therefore distinct operations.

\subsection{Topic keys and graph identifiers}
The graph builder uses both an internal lookup key and a serialized topic identifier. The lookup key is a tuple of the five stored W-tag lists, preserving their order and any placeholders. The serialized identifier instead processes categories in the fixed order Who, What, When, Where, Why, sorts the nonempty values within each category, and omits \texttt{n/a}. It retains repeated nonempty values rather than explicitly deduplicating them. If all categories are empty after this filtering, the identifier is \texttt{topic:none}.

These two identities should not be conflated. Reordering a stored tag list can change the lookup key while producing the same serialized graph-node identifier. The graph library coalesces identical node identifiers, so graph statistics count the constructed topic nodes rather than the number of internal lookup keys. All identifiers are interpreted within their case-local graph; equal strings in separate histories do not merge their notes.

Each topic connects to its note files through topic--file edges. The builder iterates over all attached, non-placeholder tags when adding canonical tag--topic edges, including resolvable Extra tags. Extra tags are also stored as file attributes but excluded from both five-W topic identities. Consequently, graph reachability through an Extra tag can include other notes sharing its topic; direct header membership still identifies only the notes explicitly carrying that tag.

\subsection{Topic-similarity edges}
The general graph constructor can additionally link two topics when at least three W categories have intersecting tag sets. It excludes paths containing \texttt{system/}, skips empty or placeholder-only categories, and records the number of matching categories and their shared values. The stored similarity edge is directed according to the constructor's pair iteration; this is not an assertion of symmetric stored adjacency. These edges belong to the reconstructed graph representation. They are not an active traversal or scoring feature of the frozen S-cleaned QA configuration.

\subsection{Exact and prefix memberships}
The frozen evaluation compiles note memberships directly from tag headers. It discards \texttt{n/a}, retains the facet with each path, and records both the notes explicitly carrying a path and the notes carrying any descendant path. A prefix can therefore have descendant members without being explicitly attached to a note. Body text is parsed separately from the generated tag header so tag and body channels remain distinguishable.

For dense level matching, each path component is rendered independently with its facet; for example, \path{what:activity/outdoor/hiking} supplies \texttt{what: activity}, \texttt{what: outdoor}, and \texttt{what: hiking}. The frozen filters use the declared level-maximum similarity and channel rules to admit note IDs. This index does not inherit all files reachable through a shared topic, and storing prefix memberships does not itself activate a separate parent, child, or sibling expansion stage. Optional traversal experiments and vocabulary-preserving flat-index controls retain their own configurations.

\subsection{Construction checks and interpretation}
Small offline checks of the frozen constructors confirm the distinction between ordered lookup keys and sorted topic identifiers, Extra-tag graph reachability and direct membership, exact and descendant-prefix links, alias nodes, and the three-category similarity rule. These are implementation contract checks, not new benchmark measurements. The saved graph-statistics study already reconstructs the production graph; clarifying the construction rules does not recalculate or change its reported counts. Retrieval comparisons and structural ablations remain the evidence for the measured usefulness of the representation.

\section{Candidate matching, gating, and recovery details}
\label{app:candidate-details}

\begin{table}[t]
\centering
\small
\begin{tabular}{lcc}
\toprule
Setting & Qwen & Gemma \\
\midrule
Dense tag cosine threshold & 0.15 & 0.10 \\
Minimum body-term overlap & 1 & 1 \\
Maximum body-fringe additions & 96 & None \\
\bottomrule
\end{tabular}
\caption{Frozen S-cleaned admission settings. Qwen and Gemma identify ingestion conditions; both combine lexical and dense tag matches with the stated facet gate.}
\label{tab:frozen-admission-settings}
\end{table}

\subsection{Units, channels, and normalization}
The frozen S-cleaned filters operate on individual stored notes. Generated tag headers and source bodies supply separate features. The historical names \texttt{SessionFeatures} and \texttt{session\_ids} can therefore hold note IDs; they do not imply that admission first selects an entire source session. Exact and descendant-prefix memberships follow Appendix~\ref{app:index-details}.

The initial token filter lowercases text, extracts ASCII alphanumeric runs, removes its fixed stopword list, and drops single-character nondigits. The list is:
\begin{Verbatim}[fontsize=\scriptsize,breaklines=true,breakanywhere=true]
a an and are as at be been by did do does for from had has have how i in
is it its me my of on or our she that the their them there these they
this to was were what when where which who why will with would you your
\end{Verbatim}
Comparison forms retain original words and add conservative plural and progressive-verb forms plus the curated relax, forest, and make lexical families. Explicit exceptions prevent indiscriminate stemming. Derived generic-root forms are removed on the query side while the original query word is retained. These lists and exceptions are versioned in the frozen comparison code. Body overlap counts original query terms with matching forms and uses a threshold of one. If token filtering removes every query term, the body filter returns all notes, a deliberate guard that also prevents the zero-evidence facet gate from firing.

\subsection{Lexical tag admission}
The selected lexical configuration is \path{wordnet_specificity}. For each filtered query token, WordNet expansion examines the first three returned synsets, collects lowercase lemma names longer than one character, excludes names containing underscores or hyphens, removes the original token, sorts the remaining names, and retains at most eight. The union of aliases is appended to the original query. This expansion affects the lexical tag channel; the dense question and the body-overlap channel use the original question.

A prefix node is eligible when at least one expanded query term matches its normalized path forms. Its specificity score sums matched-term IDF, adds $0.10d/d_{\max}$ for depth $d$, subtracts $0.10\ln(1+u)$ for descendant-note count $u$, and adds 0.10 for query-facet agreement. For $N$ eligible nodes and matched-term frequency $n_w$ over those nodes, $\mathrm{IDF}(w)=1+\ln((N+1)/(n_w+1))$; $d_{\max}$ is the maximum depth over all indexed nodes. The sort order prioritizes matched-term count, then score, fewer reached notes, greater depth, and node ID. Qwen's lexical call uses a 100,000-tag safety limit; Gemma's call allows the full node count. The frozen controls admit all matching tags in the evaluated cases, so their candidate sets are not a small top-$k$ tag selection. The lexical score's facet cue treats How as What; recovery facet inference below separately distinguishes How long and How often.

WordNet data must be available to regenerate this lexical channel. The saved native channel exports remain the exact comparison inputs; the source algorithm alone does not attest the bytes of a separately installed lexical resource.

\subsection{Dense independent-level admission}
The encoder is \path{sentence-transformers/all-MiniLM-L6-v2}, with the frozen snapshot \path{1110a243fdf4706b3f48f1d95db1a4f5529b4d41}. Each component is rendered with its facet, replacing underscores by spaces. For \path{what:activity/outdoor/hiking}, the inputs are \texttt{what: activity}, \texttt{what: outdoor}, and \texttt{what: hiking}. For an attached path $p$ in facet $f$, the score is
\[
s(q,f,p)=\max_j\cos\bigl(e(q),e(f:p_j)\bigr).
\]
Embeddings are normalized, and the question embedding is compared with component embeddings by dot product. A path is admitted at score greater than or equal to 0.15 for Qwen or 0.10 for Gemma, and contributes its exact note members. Full-path scoring, specificity-weighted dense scores, facet-relative margins, and facet-only dense restriction are separate conditions, not active rules of these native pools.

\subsection{Facet inference and gate boundary}
Facet inference uses explicit alphabetic question words. Who, When, Where, and Why select their respective facets; What and Which select What. The first How selects When if the immediately following word is Long or Often, and What otherwise. Cues can select multiple facets; no recognized cue yields an empty facet set. A note enters $F(q)$ when it has at least one non-placeholder tag in any requested facet. Extra is not a fallback facet.

The gate condition is specifically that both lexical tag membership $L(q)$ and original-question body overlap $B(q)$ are empty. It is not a test that $L(q)\cup D_\tau(q)$ is empty. Thus a nonempty dense-only pool can still receive $F(q)$, while a nonempty body-overlap pool can block facet addition even though those body notes are not automatically admitted. The submitted lexical tag/body empty-pool gate and always-on-facet alternatives are distinct filter conditions.

\subsection{Qwen body-fringe recovery}
After forming $A_{0.15}(q)$, Qwen considers only $B(q)\setminus A_{0.15}(q)$. It embeds the original question and each source body without the generated tag header, using the historical model window of 256 wordpieces rather than a full-body chunk maximum. Fringe notes are sorted by descending cosine and lexicographic note ID for ties. At most the first 96 strictly positive-scoring notes are added. Zero and negative scores are excluded. The resulting pool can be larger than 96, because lexical, dense-tag, and gated-facet notes already belong to the base. No additional body-fringe step runs for Gemma.

\subsection{Saved-export and ranker interface}
Qwen ranking loads the \texttt{standard} note-ID export from the recovery audit. Gemma ranking loads \path{tags_gated_facet} from the saved channel exports, explicitly combining their lexical and dense tag channels before applying the gate. The upstream channel-generation file also records a dense-selected condition; that metadata does not override the actual ranking loader's union rule. Both memberships must agree with the saved native ranked-note populations before a comparison is accepted.

Candidate membership is unordered. The frozen ranker receives the selected IDs with neutral admission provenance; its selected source-priority and channel-agreement weights are zero. It does not perform a hard tier sort or use the later soft-tier prior. The candidate-policy ablations vary membership while retaining their declared ranking features, so body-only admission is not equivalent to removing all tag information from ranking. The 325/318 S-cleaned reference populations, corpus snapshot, and upstream selection qualifications remain fixed; other benchmark and historical control profiles retain their own recorded settings.

\section{Ranking, normalization, and context construction}
\label{app:ranking-packing-details}

\subsection{Frozen scorer and feature weights}
Both S-cleaned references use \path{lastgold_combined_n50_max30}, with the default deterministic profile, combined semantic representation, equal deterministic/semantic fusion, and a 0.30 max-note session prior. Table~\ref{tab:frozen-ranking-weights} gives the active deterministic weights before channel fusion. They sum to one. Body-overlap fraction, tag-overlap fraction, source priority, channel agreement, unconditional recency, and standalone query-recency signals have zero weight. The separate answer-bearing and temporal-support additions, duplicate penalty, aspect-coverage bonus, and session-repeat penalty are also zero. Date agreement and update-sensitive recency within the deterministic score remain active.

\begin{table}[t]
\centering
\small
\begin{tabular}{lr}
\toprule
Deterministic feature & Weight \\
\midrule
Body IDF coverage & 0.1000 \\
Body BM25 & 0.0875 \\
Exact rare-term coverage & 0.0375 \\
Body phrase overlap & 0.0125 \\
Body lexical focus & 0.0125 \\
Tag IDF coverage & 0.1625 \\
Tag specificity & 0.0625 \\
Question-facet agreement & 0.0250 \\
Entity agreement & 0.1250 \\
Date agreement & 0.1250 \\
Concept proximity & 0.1250 \\
Status agreement & 0.0625 \\
Supersession & 0.0625 \\
\bottomrule
\end{tabular}
\caption{Active weights in the frozen S-cleaned deterministic channel, shared by Qwen and provisional Gemma. Each raw signal is first max-normalized over the admitted candidate pool.}
\label{tab:frozen-ranking-weights}
\end{table}

\subsection{Lexical, tag, and structured signals}
Raw body surface tokens are lowercase ASCII alphanumeric runs. Tag surface tokens are derived from the union of un-faceted stored paths with slashes and underscores replaced by spaces. Query terms use the stopword and morphological rules in Appendix~\ref{app:candidate-details}; surface-token features retain their separately stated tokenization. Comparisons remove generic derived forms while retaining the original word. All note-store document frequencies are computed before candidate restriction.

For $N$ notes, the body and tag form channels each use $\mathrm{IDF}(w)=1+\ln((N+1)/(\mathrm{df}(w)+1))$. Body/tag IDF coverage divides the IDF sum of matched original query terms by that of all query terms, with unseen terms assigned weight one. A query term matches when its comparison forms intersect the corresponding document forms. Exact rare-term coverage instead uses distinct surface tokens and a shared body-or-tag document frequency; unseen query surface tokens contribute one to the denominator and zero to the numerator. Empty denominators are replaced by one.

BM25 uses exact surface-token occurrences in the body, distinct query surface tokens, $k_1=1.5$, $b=0.75$, and $\ln(1+(N-\mathrm{df}+0.5)/(\mathrm{df}+0.5))$ IDF. Its average length is over all indexed note bodies. Phrase overlap is the fraction of distinct adjacent query surface-token pairs present in the body. Lexical focus is the number of matched query terms divided by the square root of body surface-token length, with length floored at one. Tag specificity is the largest matched path depth divided by five, capped at one. Facet agreement is one if inferred question facets intersect the note's faceted paths, and zero otherwise.

Entity agreement uses query words that are uppercase, or capitalized after the first word, excluding question words and month names; it measures their lowercase surface overlap with body or tags. Date agreement uses query month names, weekdays, and digit tokens of length one, two, or four. Matching document terms include body/tags plus the source timestamp's year, day, full month, and weekday. Both features are zero when the query supplies no corresponding terms.

For query terms $Q$, present terms $P$, and the smallest body-token window of width $W$ containing every present term, concept proximity is $(|P|/|Q|)(|P|/\max(|P|,W))$. Fewer than two query terms, or fewer than two present terms, yields zero. Status agreement is the fraction of query-indicated status categories also present in the body. The fixed surface-word cue sets are:
\begin{Verbatim}[fontsize=\scriptsize,breaklines=true,breakanywhere=true]
planned: plan planned planning schedule scheduled intend intended
completed: complete completed finish finished done
canceled: cancel canceled cancelled abandon abandoned
denied: deny denied never not no
hypothetical: if maybe might possibly consider considering
\end{Verbatim}
Supersession activates for recent/current-state questions; it is the note's full-store recency multiplied by one for update-marked bodies and one-half otherwise. Recency is the zero-based ordinal rank among timestamped notes, sorted by timestamp then note ID and scaled by $\max(1,n_{\mathrm{dated}}-1)$; undated notes receive 0.5.

The exact cue sets and lexical exceptions are versioned in \path{token_comparison.py} and \path{retrieval/ranking_signals.py}. Recent cues are current, currently, latest, now, recent, recently, and today (also the phrase most recent). Current-state phrases additionally include where do I live, where am I, what is my, and who is my. Update markers are changed, currently, instead, latest, moved, now, switched, updated, and the phrase no longer. These are fixed rules, not inferred question-type labels.

\subsection{Normalization, fusion, and session support}
Let $x_j(q,m)$ be a raw nonnegative feature for $m\in C(q)$. The frozen call computes raw features only for the supplied candidates, while its extractor retains full-store IDF, length, and date statistics. It then applies
\[
\widehat{x}_j(q,m)=\frac{x_j(q,m)}{\max_{u\in C(q)}x_j(q,u)},
\]
using zero when that maximum is zero. Define $\mathrm{MM}_{C}(v)(m)=(v(m)-v_{\min})/(v_{\max}-v_{\min})$ over $C(q)$. An empty pool returns an empty mapping; a constant nonempty score map becomes all zeros. The deterministic score is $S_d=\mathrm{MM}_{C}(\sum_j w_j\widehat{x}_j)$, and the semantic score is $S_s=\mathrm{MM}_{C}(\cos(e(q),e(t_m)))$.

The combined text $t_m$ joins lexicographically sorted, un-faceted full tag paths with \texttt{ | }, followed by the body in the literal format \texttt{Tags: <paths>} and a newline then \texttt{Note: <body>}. If one field is empty, the available field is returned without those labels. The original question has no added query prefix. The encoder is \path{sentence-transformers/all-MiniLM-L6-v2}, using the identical snapshot specified in Appendix~\ref{app:candidate-details}, with normalized embeddings and the native 256-wordpiece sequence limit. Document embeddings can be indexed before questions; each query is encoded once across the indexed fields. The selected semantic score uses the combined field alone. Separate tag/body fusion and full-body chunkmax are other conditions.

The base and final scores follow Section~\ref{sec:method-ranking}. Session support takes the maximum base score among admitted notes from the same benchmark source session. It does not admit additional notes or use excluded notes in the maximum. Sorting uses decreasing final score then lexicographic note ID. The optional normalized-score helper applies a final min--max transform after the session prior; it preserves this order, including ties. The native condition uses neither session-first/round-robin ordering nor a diversity reranker. Its exported membership receives neutral admission provenance (all notes marked as tag-reached at tier one); zero provenance weights prevent these synthetic flags from changing scores. No hard tier sort or later soft-tier prior is active.

\subsection{Whole-body packing and reader formatting}
The QA packer scans ranking order, removes the generated first-line tag/date header using \path{render_note_body()}, and counts each remaining complete body with \texttt{o200k\_base}, permitting literal special-token text. Empty bodies and bodies exceeding the remaining allowance are skipped. Scanning continues until notes are exhausted, the token allowance is filled, or the accepted-note limit is reached. It never substitutes a body prefix. The 12-note cap counts accepted notes, so the procedure can consider later ranks after skipping a long note. Retrieval curves in the matched follow-up use the same whole-body rule at 2,048/4,096/8,192 tokens without the 12-note cap. Budget and count limits do not vary by question type.

The native QA ceiling is 16,384 body tokens and 12 accepted notes. In the saved 325 Qwen and 318 Gemma contexts, every selected list is exactly the first 12 ranking IDs. The safety ceiling therefore does not change those particular top-12 memberships. Mean packed body tokens are about 5.91K, an observed length rather than a 2K cap. Prompt instructions, JSON formatting, dates, session fields, the question, and generated answer tokens are outside this body-token count.

The LongMemEval reader serializes the selected notes as JSON records with \path{retrieval_rank}, \path{recorded_date}, \path{source_session}, and \path{content}. Records sort by recorded-date string and then retrieval rank. A date comes from note metadata, falling back to a date at the start of its filename, or \texttt{unknown}. The session field uses metadata's session ID, falling back to the source ID. The prompt includes the question date and uses the chain-of-note instruction to identify relevant information, combine it with dates, and end with \texttt{Final answer:}. It permits abstention when notes do not answer the question. The frozen reader is \texttt{gpt-4.1-mini}, temperature zero, with an 800-token output allowance; its judge is \texttt{gpt-4o-2024-08-06}, temperature zero, with a 10-token allowance. Hosted serving checkpoints are not made immutable by recording these identifiers; saved requests and outputs identify the reference.

\subsection{Historical metrics and verification scope}
The original ranker CSV's legacy token-budget columns use a different boundary rule: consume the final note's visible prefix and stop, with answer-span visibility used for applicable evidence metrics. Those columns must not be substituted for the matched whole-body retrieval tables. The saved QA runner already uses whole-body skip-and-continue packing. Revising the method description does not change either historical result.

Frozen source identities and resolved run settings establish the scorer, independently of mutable development defaults. Offline checks exercise the canonical score/normalization/packing helpers and compare saved contexts with the pinned corpus and reader requests; they do not regenerate semantic rankings or QA. Model-selection history and the 325/318 evaluation populations remain part of Experimental Setup. Other benchmarks and historical profiles retain their recorded settings, including the historical Qwen ATANT 40\% prior, rather than inheriting this S-cleaned profile.

\section{Evaluation identities, controls, and provenance}
\label{app:evaluation-details}

\subsection{Code and memory artifacts}
\label{app:project-resources}
The project resource locations are:
\begin{itemize}
\item Code: \url{https://github.com/YuShuRChen/mem_retrieval}.
\item Ingested memories: \url{https://huggingface.co/datasets/TGMR/four_pass_ingestion}.
\end{itemize}
The reported comparisons use the frozen corpus snapshot and configuration profiles identified below; later repository or dataset revisions do not change these references.

\subsection{Benchmark and corpus identities}
The matched S-cleaned payload is \path{benchmark/longmemeval/longmemeval_s_cleaned.json}, SHA-256
\begin{Verbatim}[fontsize=\scriptsize,breaklines=true,breakanywhere=true]
d6f21ea9d60a0d56f34a05b609c79c88a451d2ae03597821ea3d5a9678c3a442
\end{Verbatim}
The baseline QA verification matches this payload to the public benchmark file and checks source-body materialization. The corpus reference is the immutable Git snapshot {\small\href{https://huggingface.co/datasets/TGMR/four_pass_ingestion/resolve/submission%2Farr-oct-2026/taggraph-arr-oct-2026-corpus.bundle}{\path{03e2b6940044b36fb2ce1b9354ad2b53260b05f1}}}, rather than a mutable ingestion working directory. The original Git snapshot is distributed as a bundle on the frozen dataset branch. Its model-specific case trees and the exact 325/318 question IDs are recorded in the frozen profile. Qwen/Gemma comparisons remain within each corpus; the shared-318 sensitivity retains separate ingestion and recovery conditions.

The primary populations are the saved ranker-evaluation questions with resolvable exact-source mappings. They are not every question in each parent corpus. Five Qwen IDs are abstention-flagged despite nonempty source mappings; the recorded abstention judge dispatch and all 325 denominators are retained. Full-500 Qwen evaluation additionally includes development and other source-mapping cases. The provisional Gemma parent contains 487 complete cases; later recovery of the remaining cases does not alter this reference.

LoCoMo controls retain the saved 893-question populations, five conversations each. Their protocol records zero Qwen and four Gemma excluded reference rows; the Gemma rows are exported separately. ATANT controls retain 1,306 questions and 179 stories each; the historical 1,303-question filter-evaluation slice is not substituted. ATANT marker-bearing notes are a separate relevance criterion from annotated dialogue/source-turn evidence.

\subsection{Case grouping and comparison scope}
The ranker partition hashes the UTF-8 string
\begin{Verbatim}[fontsize=\scriptsize,breaklines=true,breakanywhere=true]
taggraph-ranking-v1\0<benchmark>\0<split>\0<case_id>
\end{Verbatim}
with SHA-256, interprets the first eight digest bytes as an unsigned big-endian integer divided by $2^{64}$, and assigns values below 0.30 to development. All questions in a case share the assignment. Earlier filter-development stages used a different partition; exact comparison IDs are loaded from the saved reference rather than regenerated to claim end-to-end independence. Subsequent candidate, flat, ancestor, and facet controls preserve these IDs and report all arms without adopting a new evaluation-selected pipeline.

Case-bootstrap intervals use 10,000 paired resamples. The S-cleaned baseline/tag-extension analysis uses seed 20261125; candidate, ancestor, flat, facet and benchmark-control studies retain seed 20261126 where specified. LoCoMo and ATANT resample whole conversations/stories with their questions. Intervals are marginal percentile intervals and omit upstream selection, extraction and repeated-generation variation. Per-type analyses are descriptive, and equal question IDs do not make Qwen/Gemma a causal extractor-only intervention.

\subsection{Baseline scoring and encoder windows}
BM25 indexes either the unchanged stripped body or the literal header followed by a blank line and body. Its $k_1=1.5$ and $b=0.75$ remain fixed across those representations. Dense controls use the pinned MiniLM snapshot in Appendix~\ref{app:candidate-details}, normalized embeddings, and cosine similarity. Full-body windows contain at most 254 source wordpieces with overlap 32, leaving space for special tokens. Decoded windows are shortened when necessary so every actual encoded input fits 256 tokens, preserving overlap and the final tail. Note scores take the maximum query/window cosine. Tag-plus-body chunkmax retains all body windows and adds independent literal-header windows; it does not simply prepend a long header to every body window. Prefix truncation remains a different diagnostic arm.

Hybrid scoring is the equal-channel sum of reciprocal ranks $1/(60+r)$ from BM25 and chunkmax orders. Ties use note ID. These baselines search all notes, and the matched-count diagnostic cuts their rankings at each question's native candidate count. That matches count, not body-token volume, computation, or measured latency. Body costs always exclude generated headers, including when headers help retrieval.

\subsection{Frozen profiles and verified outputs}
The S-cleaned native profile is \path{lastgold_combined_n50_max30}. Qwen adds positive-cosine recovery from its body-overlap fringe; provisional Gemma does not. Admission, feature normalization and source-session support follow the model-specific contracts in the Method appendices. The LoCoMo controls reuse their saved native references rather than assuming that a S-cleaned CLI default describes every benchmark. In ATANT, Qwen preserves the historical 40\% max-note session prior and full-case raw-signal normalization; Gemma preserves its 30\% prior with candidate normalization. Within each ATANT panel, candidate policies share the model's scorer, corpus, questions and marker labels.

The native retrieval source is preserved on branch \href{https://github.com/YuShuRChen/mem_retrieval/tree/submission/arr-oct-2026}{\path{submission/arr-oct-2026}}, based on source commit {\small\path{a6f962c42ba948fb3ebc7f992e81fcb8e6359638}}. Its profile pins 354 source/configuration files, corpus case trees, benchmark bytes, model files and saved native artifacts. Offline verification checks all 643 native contexts against saved rankings; independent body-token recounts and cached-reader-content checks cover 7,716 selected note bodies. These checks attest the reference and executed contracts without regenerating embeddings or hosted answers. Archived ingestion manifests include resumed policy histories, so later repair code is not retroactively attributed to every stored note.

The matched retrieval, tag-extension, candidate, hierarchy, ancestor, flat, facet and cross-benchmark bundles retain protocols, run/verification records, per-question results and executed-source identities under \path{artifacts/evaluation_results/}. Baseline QA bundles retain prepared rankings, question manifests and cached reader/judge requests. Model aliases alone do not attest immutable historical extractor or hosted serving checkpoints. The reported results use the archived corpus, configuration profiles, and saved outputs identified above.

\subsection{Relationship to the submission-era configuration}
The follow-up retains the submitted ingestion architecture, tag-note index, ranking family, and whole-note packing. It adds dense tag matching and Qwen body-overlap recovery, changes the strongest-note prior from 50\% to 30\%, and removes the submitted Gemma temporal term. Corpus completion and reader/context settings also change. Consequently, matched follow-up baselines isolate a current comparison; the difference from the submitted Stopwords QA diagnostic is not an isolated retrieval-refinement effect. Historical experiments remain in a separately labeled evidence group.

\subsection{Additional answering and worked diagnostics}
\label{app:diagnostic-scope}
Additional saved native answers provide descriptive context. Qwen reaches 427/500 correct (85.40\%) over all S-cleaned questions, including development cases. Provisional Gemma reaches 267/318 (83.96\%) on its separate ranker-evaluation population. These references do not change the primary 325-question paired QA comparison or supply matched Gemma baseline QA.

Saved oracle-input Qwen answering uses 327 exact-evidence evaluation questions from LongMemEval's supplied gold sessions. It records 297/327 correct (90.83\%), with 312/327 complete top-12 evidence sets and the same reader/judge and 16,384-body-token ceiling. This is a separate population testing ordering and synthesis with distractor sessions removed, not gold-first ordering over the same S-cleaned histories, a full-context baseline, or oracle tag extraction. The incomplete Gemma oracle progress sample is not a completed comparison.

A separately preserved 324-question compatibility run compares the submission-era Stopwords retrieval algorithm with the selected ranker over shared Qwen notes, reader, prompts and top-12 context limits. It records 242/324 correct (74.69\%) for Stopwords versus 274/324 (84.57\%) for the selected method, with 42 selected-only and 10 Stopwords-only successes. All 324 IDs are in the primary 325-question population, whose saved native answers reproduce the 274 numerator on that subset. The run predates a completion-policy correction and is not a replay of the submitted selected Exp.5 configuration. It remains separate from the main baseline table and does not assign the change to one retrieval weight.

Mechanical residual inspection uses 30 deterministically sampled LoCoMo misses per model and a separate census of 37 Qwen/32 Gemma historical ATANT no-gold misses. The 59/60 LoCoMo pre-ranking-completeness count localizes failure after admission. The historical ATANT census finds 62/69 nonempty pools that an empty-only gate cannot expand; it does not show that every one is repaired by opening the gate. Saved-source worked interventions change coverage under their own historical filters/scorers. Semantic failure categories are provisional single-assistant interpretations, not human tag-quality annotation or isolated causal scoring mechanisms. Historical cost/missingness cohorts, later soft-tier anchors and old diffusion studies remain outside the current frozen efficacy tables.


\section{Extraction Prompts}
\label{app:prompt}

The four logical stages use the prompt family excerpted below, with long
example lists trimmed for space (marked \texttt{[...]}). The Qwen and Gemma
ingestion conditions share this prompt family;
\texttt{\{history\}}, \texttt{\{text\_user\}}, and
\texttt{\{text\_assistant\}} are filled per turn with the previous-turn
context and the current turn's source text. Exact prompt fingerprints and
policy continuation are recorded in the corpus manifests
(Appendix~\ref{app:ingestion-details}). These excerpts do not enumerate
targeted repair requests, and shared prompts do not make the two corpus
populations or retrieval configurations identical. None of the four
templates asks for a replacement natural-language summary.

\subsection{Pass 1: User Concept Extraction}

\begin{Verbatim}[fontsize=\scriptsize,breaklines=true,breakanywhere=true]
Extract retrieval-relevant concepts explicitly communicated in the CURRENT
USER TURN.

This pass does not create ontology tags. It identifies grounded candidate
concepts that will be mapped to ontology tags in a later pass.

### Use of Previous Context

Use the previous context only to resolve references in the current user turn,
such as pronouns, omitted subjects, or phrases like "that one" or "yes, I did."
Do not extract concepts that appear only in the previous context.

### Output

Return only strictly valid JSON with this schema:

{
  "concepts": [
    { "type": "", "category": "", "content": "", "evidence": "" }
  ],
  "non_memory_tags": [
    { "tag": "", "evidence": "" }
  ]
}

Always return both arrays. At least one array must be non-empty.
`non_memory_tags` are temporary classification labels, not ontology tags.

Allowed types: entity, topic, fact, constraint, goal, reason, preference,
action, event, temporal, location, attribute.
Allowed 5W+Extra categories: who, what, when, where, why, extra.

[... 5W+Extra category definitions and a worked example, as in Section 3.1 ...]

### Concept Extraction Rules

1. Extract all important concepts that could help retrieve or distinguish this
   interaction later.
2. Extract only information explicitly supported by the current user turn.
3. Each concept must represent exactly one retrievable semantic unit.
[... full rule list, examples, and the Preference / Content / Evidence /
Non-memory Classification / Do-Not-Infer subsections ...]

### Retrieval Completeness Check

Before returning, compare the extracted concepts against the current user
turn. Pay particular attention to named people, organizations, products,
works, and locations; specific actions, events, outcomes, and relationships;
quantities, prices, percentages, measurements, and counts; dates, times,
durations, frequencies, and ranges; meaningful types, attributes, conditions,
constraints, and negation. Do not extract every minor detail.

Previous context:
{history}

Current user turn:
{text_user}
\end{Verbatim}

\subsection{Pass 2: Assistant Concept Extraction}

\begin{Verbatim}[fontsize=\scriptsize,breaklines=true,breakanywhere=true]
Extract a compact set of retrieval-relevant concepts explicitly communicated
in the CURRENT ASSISTANT TURN.

This is a retrieval index for the complete interaction, not an exhaustive
outline of the response. Use the user turn only to resolve references; do
not extract information that appears only in the user turn.

### Output

Return only strictly valid JSON (same "concepts" / "non_memory_tags" schema
as Pass 1).

Allowed types: entity, topic, fact, constraint, goal, reason, action, event,
temporal, location, attribute, recommendation, solution_step, explanation,
comparison, conclusion, reference, claim.

[... 5W+Extra category definitions for the assistant pass, a worked example,
and the What-to-Prioritize / Compact-Representation subsections ...]

### Assistant Claims

Use type "claim" only for an explicit evaluation the assistant makes about its
own answer (correct, safe, complete, successful, effective, optimal,
guaranteed). Record the assertion without treating it as verified.

### Avoid Repeated User Information

Do not extract information that merely repeats the user turn without adding
new retrieval value.

[... Non-memory Classification examples and the Retrieval Distinguishability
Check, mirroring Pass 1 ...]

Current user turn:
{text_user}

Current assistant turn:
{text_assistant}
\end{Verbatim}

\subsection{Pass 3: Ontology Mapping}

\begin{Verbatim}[fontsize=\scriptsize,breaklines=true,breakanywhere=true]
Map every supplied memory candidate to exactly one retrieval-oriented ontology
tag.

Candidates have already been extracted and grounded in the source
interaction. Their 5W+Extra categories have already been assigned. Only map
each complete concept to a tag; do not re-extract, recategorize, merge,
prune, repair, verify, complete, or evaluate candidates.

### Output

Return only strictly valid JSON:

{ "mappings": [ { "candidate_id": "", "tag": "" } ] }

### Coverage

- Return exactly one mapping for every supplied candidate_id.
- Do not omit, duplicate, merge, or invent candidate IDs.
- Never return an empty tag, null, "n/a", "none", or "unknown".

### Candidate Type and Tag Parent

Use candidate type as semantic guidance, but do not mechanically copy it into
the tag path (e.g. type `preference`, content "prefers concise answers" maps
to `style/concise_answers`, not `preference/concise_answers`).

[... Special Candidate Types (Preference, Assistant Claim) and the full Tag
Construction and Ontology Reuse rules ...]
\end{Verbatim}

Each candidate is shown a relevance-selected subset of the current ontology
rather than the full tree. The subset is built with a lexical, rule-based
matcher rather than embeddings or BM25: candidate content is compared against
existing ontology paths and tiered into exact-path, exact-token-sequence,
parent/child, and token-overlap matches, then filled greedily, highest tier
first, up to 48 ontology paths per batch (\texttt{MAPPING\_ONTOLOGY\_CANDIDATE\_LIMIT}).

\subsection{Pass 4: Canonicalization and Consolidation}

Groups are formed deterministically before any model call: proposed paths and
their candidate existing alternatives are connected by the same lexical
matcher used in Pass 3, thresholded at a fixed match score
(\texttt{GROUP\_MATCH\_THRESHOLD}), and connected components become groups. A
group resolves without a model call only in two cases: a single proposed tag
with no competing existing alternative, or a single proposed tag with exactly
one exact-matching existing alternative. Every other group, including every
case with a genuine competing alternative, is sent to the prompt below.

\begin{Verbatim}[fontsize=\scriptsize,breaklines=true,breakanywhere=true]
You are a memory ontology reviewer resolving a group of semantically related
proposed tags and candidate existing ontology paths. Your task is to
partition the candidate IDs into one or more distinct semantic concepts.

### Group Key
{group_key}

### Grounded Candidates
{candidates_json}

### Proposed Tags
{proposed_tags_json}

### Existing Ontology Alternatives
{alternatives_json}

### Rules
1. Every candidate ID listed in Grounded Candidates MUST be assigned to
   EXACTLY ONE resolution object in the `resolutions` list.
2. For each resolution object, choose the decision:
   - `reuse_existing`: use when the candidates match a supplied existing
     alternative path that preserves their semantic meaning.
   - `retain_proposed`: use when the candidates represent a distinct
     semantic concept not covered by any supplied existing alternative.
3. You MUST NOT invent, broaden, alter, or rename any tag path. Use ONLY
   supplied exact tag strings. When uncertain whether two candidates are
   equivalent, prefer separate partitions.
4. You MUST NOT produce duplicate final `tag` paths across different
   resolution objects in the response.
5. PRESERVE essential retrieval-relevant distinctions: negation, numeric
   quantity, condition/constraint, actor/recipient/relationship,
   direction/order, subtype/modifier, time/location, reason/purpose/outcome.
   Sharing the same subject or broad topic is not sufficient for
   equivalence.
6. Provide a specific, non-generic `reason` for each decision.

### Response Format
Respond ONLY with a single valid JSON object:
{
  "resolutions": [
    {
      "candidate_ids": ["u1", "u2"],
      "decision": "reuse_existing",
      "tag": "activity/pottery_relaxing",
      "reason": "Both candidates describe pottery as calming or relaxing."
    }
  ]
}
\end{Verbatim}

\section{Detailed frozen retrieval and representation results}
\label{app:frozen-results}
These tables project the saved evidence without changing populations, original scores or the selected pipeline. Main-paper point estimates are interpreted with the paired intervals described in the text; the complete per-question and interval exports remain in the corresponding result bundles. All tables retain their stated corpus versions, question populations, and evaluated configurations.

Tables~\ref{tab:primary-budgets}--\ref{tab:primary-common} cover full-store baselines, tag augmentation, and shared-question sensitivity. Table~\ref{tab:primary-candidate} retains all unranked admission conditions; Tables~\ref{tab:primary-policies-qwen} and~\ref{tab:primary-policies-gemma} give their final retrieval and budget outcomes after rescoring each pool, including its normalization and session maxima. Body-only names the admission channel and retains tag-derived ranking features; union and simple two-tier provenance coincide under zero provenance weights.

Tables~\ref{tab:primary-graph}--\ref{tab:primary-flat} describe the reconstructed graph and test ranking representations on explicitly stated candidate pools. Leaf-only changes vocabulary and input-window allocation, so it is not a graph-edge-only intervention. Table~\ref{tab:primary-facets} changes all tag channels together for each named facet; bodies and source dates remain. Corpus-dependent recovery rules and multiple marginal comparisons qualify facet attribution.

LoCoMo intervals cluster by five conversations; ATANT intervals cluster by 179 stories. The benchmark/profile exceptions in Appendix~\ref{app:evaluation-details} apply to Tables~\ref{tab:primary-locomo} and~\ref{tab:primary-atant}; these tables do not report QA accuracy. The descriptive QA groups in Table~\ref{tab:primary-types} retain the same retrieval/context policy, and their denominators sum to 325. No policy is selected from these subgroup outcomes.

\begin{table*}[tp]
\centering\small
\setlength{\tabcolsep}{5pt}
\begin{adjustbox}{max width=\textwidth}
\begin{tabular}{llrrrr}
\toprule
Corpus & Method & Every@12 & Every 2K & Every 4K & Every 8K \\
\midrule
Qwen & Native & 89.23\% & 62.77\% & 82.46\% & 91.08\% \\
Qwen & BM25 body & 74.77\% & 55.69\% & 68.92\% & 77.85\% \\
Qwen & Dense body prefix & 73.54\% & 44.00\% & 63.69\% & 80.62\% \\
Qwen & Dense body chunks & 72.31\% & 45.23\% & 63.69\% & 77.85\% \\
Qwen & Hybrid body & 81.23\% & 54.77\% & 70.77\% & 85.85\% \\
Qwen & BM25 tags+body & 78.77\% & 60.00\% & 73.85\% & 81.54\% \\
Qwen & Dense tags+body prefix & 73.54\% & 45.54\% & 64.00\% & 80.62\% \\
Qwen & Dense tags+body chunks & 76.92\% & 46.77\% & 67.69\% & 80.92\% \\
Qwen & Hybrid tags+body & 84.00\% & 56.31\% & 77.23\% & 87.38\% \\
Gemma & Native & 90.25\% & 64.47\% & 83.96\% & 92.45\% \\
Gemma & BM25 body & 74.84\% & 55.97\% & 68.87\% & 77.99\% \\
Gemma & Dense body prefix & 73.90\% & 44.34\% & 63.84\% & 80.82\% \\
Gemma & Dense body chunks & 72.64\% & 45.60\% & 63.84\% & 77.99\% \\
Gemma & Hybrid body & 81.45\% & 54.72\% & 70.75\% & 86.16\% \\
Gemma & BM25 tags+body & 78.62\% & 58.81\% & 73.27\% & 83.33\% \\
Gemma & Dense tags+body prefix & 80.19\% & 49.06\% & 70.44\% & 84.91\% \\
Gemma & Dense tags+body chunks & 77.67\% & 47.48\% & 68.24\% & 84.28\% \\
Gemma & Hybrid tags+body & 84.91\% & 57.23\% & 76.10\% & 88.05\% \\
\bottomrule
\end{tabular}
\end{adjustbox}
\caption{S-cleaned ordering and whole-body budget results, $n=325$ Qwen and $n=318$ Gemma. K denotes body tokens and does not denote QA accuracy.}\label{tab:primary-budgets}
\end{table*}

\begin{table*}[tp]
\centering\small
\setlength{\tabcolsep}{5pt}
\begin{adjustbox}{max width=\textwidth}
\begin{tabular}{llrrr}
\toprule
Corpus & Comparison & Every@12 change (pp) & 95\% CI (pp) & Left wins / right wins / ties \\
\midrule
Qwen & bm25\_tags\_body - bm25\_body & +4.00 & [+1.85, +6.46] & 14 / 1 / 310 \\
Qwen & dense\_tags\_body\_prefix - dense\_body\_prefix & +0.00 & [-4.31, +4.31] & 26 / 26 / 273 \\
Qwen & dense\_tags\_body\_chunkmax - dense\_body\_chunkmax & +4.62 & [+2.15, +7.38] & 18 / 3 / 304 \\
Qwen & hybrid\_tags\_body\_rrf60 - hybrid\_bm25\_chunkmax\_rrf60 & +2.77 & [+0.62, +4.92] & 11 / 2 / 312 \\
Qwen & taggraph\_frozen - bm25\_tags\_body & +10.46 & [+7.08, +14.15] & 36 / 2 / 287 \\
Qwen & taggraph\_frozen - dense\_tags\_body\_prefix & +15.69 & [+11.69, +20.00] & 54 / 3 / 268 \\
Qwen & taggraph\_frozen - dense\_tags\_body\_chunkmax & +12.31 & [+8.31, +16.31] & 44 / 4 / 277 \\
Qwen & taggraph\_frozen - hybrid\_tags\_body\_rrf60 & +5.23 & [+2.46, +8.31] & 20 / 3 / 302 \\
Gemma & bm25\_tags\_body - bm25\_body & +3.77 & [+1.89, +5.97] & 12 / 0 / 306 \\
Gemma & dense\_tags\_body\_prefix - dense\_body\_prefix & +6.29 & [+1.89, +10.69] & 35 / 15 / 268 \\
Gemma & dense\_tags\_body\_chunkmax - dense\_body\_chunkmax & +5.03 & [+2.20, +7.87] & 19 / 3 / 296 \\
Gemma & hybrid\_tags\_body\_rrf60 - hybrid\_bm25\_chunkmax\_rrf60 & +3.46 & [+1.26, +5.97] & 13 / 2 / 303 \\
Gemma & taggraph\_frozen - bm25\_tags\_body & +11.64 & [+8.18, +15.41] & 39 / 2 / 277 \\
Gemma & taggraph\_frozen - dense\_tags\_body\_prefix & +10.06 & [+6.29, +13.84] & 36 / 4 / 278 \\
Gemma & taggraph\_frozen - dense\_tags\_body\_chunkmax & +12.58 & [+8.81, +16.35] & 41 / 1 / 276 \\
Gemma & taggraph\_frozen - hybrid\_tags\_body\_rrf60 & +5.35 & [+2.52, +8.18] & 20 / 3 / 295 \\
\bottomrule
\end{tabular}
\end{adjustbox}
\caption{Paired tag-augmentation and pipeline contrasts from the saved S-cleaned report; positive augmentation differences favor tags+body. Intervals are marginal paired case-bootstrap intervals.}\label{tab:primary-augmentation}
\end{table*}

\begin{table*}[tp]
\centering\small
\setlength{\tabcolsep}{5pt}
\begin{adjustbox}{max width=\textwidth}
\begin{tabular}{llrrr}
\toprule
Method & Qwen Every@12 & Gemma Every@12 & Qwen Every 2K & Gemma Every 2K \\
\midrule
Native & 89.31\% & 90.25\% & 62.89\% & 64.47\% \\
BM25 body & 74.84\% & 74.84\% & 55.97\% & 55.97\% \\
Dense body prefix & 73.90\% & 73.90\% & 44.34\% & 44.34\% \\
Dense body chunks & 72.64\% & 72.64\% & 45.60\% & 45.60\% \\
Hybrid body & 81.45\% & 81.45\% & 54.72\% & 54.72\% \\
BM25 tags+body & 78.93\% & 78.62\% & 60.38\% & 58.81\% \\
Dense tags+body prefix & 73.90\% & 80.19\% & 45.91\% & 49.06\% \\
Dense tags+body chunks & 77.36\% & 77.67\% & 47.17\% & 47.48\% \\
Hybrid tags+body & 84.28\% & 84.91\% & 56.29\% & 57.23\% \\
\bottomrule
\end{tabular}
\end{adjustbox}
\caption{Descriptive shared-question sensitivity on 318 common question IDs per corpus; this does not isolate a causal extractor effect.}\label{tab:primary-common}
\end{table*}

\begin{table*}[tp]
\centering\small
\setlength{\tabcolsep}{5pt}
\begin{adjustbox}{max width=\textwidth}
\begin{tabular}{lrrrr}
\toprule
Candidate pool & Qwen Every & Qwen notes & Gemma Every & Gemma notes \\
\midrule
Tag-only T & 100.00\% & 171.78 & 100.00\% & 206.85 \\
Body-only B & 95.08\% & 111.41 & 94.97\% & 111.16 \\
Union T$\cup$B & 100.00\% & 194.76 & 100.00\% & 220.16 \\
Intersection T$\cap$B & 95.08\% & 88.43 & 94.97\% & 97.85 \\
Two-tier provenance & 100.00\% & 194.76 & 100.00\% & 220.16 \\
Native & 100.00\% & 180.44 & 100.00\% & 206.85 \\
All-notes ceiling & 100.00\% & 248.49 & 100.00\% & 248.46 \\
\bottomrule
\end{tabular}
\end{adjustbox}
\caption{Unranked admission on the frozen 325/318 questions. Every is the percentage retaining all evidence; note counts are per-query means. The body channel is lexical overlap, and later ranking retains the declared tag/body features.}\label{tab:primary-candidate}
\end{table*}

\begin{table*}[tp]
\centering\small
\setlength{\tabcolsep}{5pt}
\begin{adjustbox}{max width=\textwidth}
\begin{tabular}{lrrrr}
\toprule
Candidate pool & Every@12 & Every 2K & Every 4K & Every 8K \\
\midrule
Native & 89.23\% & 62.77\% & 82.46\% & 91.08\% \\
Tag only & 89.23\% & 62.77\% & 82.46\% & 91.08\% \\
Body only & 89.23\% & 62.46\% & 81.85\% & 91.08\% \\
Union & 89.23\% & 62.77\% & 82.15\% & 91.08\% \\
Intersection & 89.23\% & 63.08\% & 82.46\% & 91.08\% \\
Two-tier (= union) & 89.23\% & 62.77\% & 82.15\% & 91.08\% \\
All notes & 89.23\% & 62.46\% & 82.15\% & 90.77\% \\
\bottomrule
\end{tabular}
\end{adjustbox}
\caption{Qwen $n=325$: each pool is rescored with the frozen ranker, including candidate-dependent normalization and session support. Budgets use whole source bodies.}\label{tab:primary-policies-qwen}
\end{table*}

\begin{table*}[tp]
\centering\small
\setlength{\tabcolsep}{5pt}
\begin{adjustbox}{max width=\textwidth}
\begin{tabular}{lrrrr}
\toprule
Candidate pool & Every@12 & Every 2K & Every 4K & Every 8K \\
\midrule
Native & 90.25\% & 64.47\% & 83.96\% & 92.45\% \\
Tag only & 90.25\% & 64.47\% & 83.96\% & 92.45\% \\
Body only & 89.31\% & 64.47\% & 83.33\% & 90.88\% \\
Union & 89.94\% & 64.47\% & 83.65\% & 92.14\% \\
Intersection & 89.62\% & 65.09\% & 83.96\% & 91.19\% \\
Two-tier (= union) & 89.94\% & 64.47\% & 83.65\% & 92.14\% \\
All notes & 89.94\% & 63.84\% & 83.96\% & 92.14\% \\
\bottomrule
\end{tabular}
\end{adjustbox}
\caption{Provisional Gemma $n=318$: each pool is rescored with the frozen ranker, including candidate-dependent normalization and session support. Budgets use whole source bodies.}\label{tab:primary-policies-gemma}
\end{table*}

\begin{table*}[tp]
\centering\small
\setlength{\tabcolsep}{5pt}
\begin{adjustbox}{max width=\textwidth}
\begin{tabular}{llrrrrr}
\toprule
Corpus & Cases & Notes & Topics & Singletons & Notes/topic & Maximum \\
\midrule
Qwen & 325 & 80,759 & 80,540 & 99.83\% & 1.003 & 9 \\
Gemma & 318 & 79,010 & 78,271 & 99.55\% & 1.009 & 13 \\
\bottomrule
\end{tabular}
\end{adjustbox}
\caption{Production graph statistics over the frozen S-cleaned stores. Singleton rates are pooled; topic IDs follow the serialization described in Appendix~\ref{app:index-details}.}\label{tab:primary-graph}
\end{table*}

\begin{table*}[tp]
\centering\small
\setlength{\tabcolsep}{5pt}
\begin{adjustbox}{max width=\textwidth}
\begin{tabular}{llrrrr}
\toprule
Corpus & Ranking representation & Every@12 & Every 2K & Every 4K & Every 8K \\
\midrule
Qwen & Native & 89.23\% & 62.77\% & 82.46\% & 91.08\% \\
Qwen & Paths, no depth & 88.92\% & 63.69\% & 81.54\% & 90.77\% \\
Qwen & Flat text, depth retained & 88.92\% & 60.31\% & 81.54\% & 90.46\% \\
Qwen & Flat text, no depth & 88.92\% & 61.54\% & 80.92\% & 90.46\% \\
Gemma & Native & 90.25\% & 64.47\% & 83.96\% & 92.45\% \\
Gemma & Paths, no depth & 89.94\% & 64.15\% & 83.33\% & 91.82\% \\
Gemma & Flat text, depth retained & 89.31\% & 64.15\% & 83.02\% & 91.82\% \\
Gemma & Flat text, no depth & 89.62\% & 63.84\% & 83.33\% & 91.19\% \\
\bottomrule
\end{tabular}
\end{adjustbox}
\caption{Grouping/depth ranking interventions on fixed native candidates and the same 325/318 questions. Flat text changes serialization; the depth-retained condition keeps its scalar feature.}\label{tab:primary-depth}
\end{table*}

\begin{table*}[tp]
\centering\small
\setlength{\tabcolsep}{5pt}
\begin{adjustbox}{max width=\textwidth}
\begin{tabular}{llrrrr}
\toprule
Corpus & Ranking representation & Every@12 & Every 2K & Every 4K & Every 8K \\
\midrule
Qwen & Native & 89.23\% & 62.77\% & 82.46\% & 91.08\% \\
Qwen & Full paths, no depth & 88.92\% & 63.69\% & 81.54\% & 90.77\% \\
Qwen & Parent+leaf, no depth & 88.00\% & 61.85\% & 80.31\% & 91.38\% \\
Qwen & Leaf only, no depth & 87.38\% & 59.38\% & 80.92\% & 89.54\% \\
Gemma & Native & 90.25\% & 64.47\% & 83.96\% & 92.45\% \\
Gemma & Full paths, no depth & 89.94\% & 64.15\% & 83.33\% & 91.82\% \\
Gemma & Parent+leaf, no depth & 88.05\% & 62.89\% & 81.76\% & 91.19\% \\
Gemma & Leaf only, no depth & 86.79\% & 60.06\% & 80.50\% & 89.62\% \\
\bottomrule
\end{tabular}
\end{adjustbox}
\caption{Ancestor ranking interventions on fixed native candidates. Depth is disabled in the full/parent+leaf/leaf arms; bodies and source metadata are preserved.}\label{tab:primary-ancestors}
\end{table*}

\begin{table*}[tp]
\centering\small
\setlength{\tabcolsep}{5pt}
\begin{adjustbox}{max width=\textwidth}
\begin{tabular}{llrrrr}
\toprule
Corpus & Filter/ranker condition & Every@12 & Every 2K & Every 4K & Every 8K \\
\midrule
Qwen & Native & 89.23\% & 62.77\% & 82.46\% & 91.08\% \\
Qwen & Flat vocabulary filter & 89.23\% & 62.77\% & 82.46\% & 91.08\% \\
Qwen & Leaf-only filter & 89.23\% & 63.08\% & 82.46\% & 91.08\% \\
Qwen & Leaf ranker; native filter & 87.38\% & 59.38\% & 80.92\% & 89.54\% \\
Qwen & Leaf filter + ranker & 87.08\% & 59.38\% & 80.92\% & 89.85\% \\
Gemma & Native & 90.25\% & 64.47\% & 83.96\% & 92.45\% \\
Gemma & Flat vocabulary filter & 90.25\% & 64.47\% & 83.96\% & 92.45\% \\
Gemma & Leaf-only filter & 89.31\% & 64.47\% & 83.33\% & 91.51\% \\
Gemma & Leaf ranker; native filter & 86.79\% & 60.06\% & 80.50\% & 89.62\% \\
Gemma & Leaf filter + ranker & 86.16\% & 59.75\% & 79.87\% & 89.31\% \\
\bottomrule
\end{tabular}
\end{adjustbox}
\caption{Flat-index, leaf-filter and leaf-ranker comparisons. Flat vocabulary preserves component matching inputs; leaf-only also removes ancestor vocabulary. Native ranker is retained unless a leaf ranker is named.}\label{tab:primary-flat}
\end{table*}

\begin{table*}[tp]
\centering\small
\setlength{\tabcolsep}{5pt}
\begin{adjustbox}{max width=\textwidth}
\begin{tabular}{llrrrr}
\toprule
Corpus & Tag intervention & Candidate Every (\%) & Every@12 (\%) & Every 2K (\%) & Body tokens retained (\%) \\
\midrule
Qwen & Native & 100.00 & 89.23 & 62.77 & 77.31 \\
Qwen & What only & 99.69 & 88.00 & 60.92 & 72.10 \\
Qwen & Without Who & 99.69 & 89.23 & 64.00 & 76.83 \\
Qwen & Without What & 100.00 & 86.77 & 60.00 & 56.37 \\
Qwen & Without When & 100.00 & 88.62 & 61.54 & 75.96 \\
Qwen & Without Where & 100.00 & 88.62 & 62.46 & 76.91 \\
Qwen & Without Why & 100.00 & 88.62 & 60.92 & 75.88 \\
Qwen & Without Extra & 100.00 & 89.23 & 62.77 & 76.40 \\
Gemma & Native & 100.00 & 90.25 & 64.47 & 86.97 \\
Gemma & What only & 99.37 & 87.11 & 64.78 & 82.70 \\
Gemma & Without Who & 99.69 & 89.31 & 65.09 & 86.74 \\
Gemma & Without What & 85.53 & 75.79 & 52.52 & 52.97 \\
Gemma & Without When & 100.00 & 88.99 & 64.15 & 86.28 \\
Gemma & Without Where & 100.00 & 89.31 & 63.21 & 86.73 \\
Gemma & Without Why & 100.00 & 89.31 & 64.47 & 85.25 \\
Gemma & Without Extra & 100.00 & 88.99 & 65.41 & 86.21 \\
\bottomrule
\end{tabular}
\end{adjustbox}
\caption{Facet ablations across tag admission and ranking on the frozen 325/318 questions. Source bodies, dates and native body-recovery rules remain. Retained body tokens measure candidate mass, not reader context.}\label{tab:primary-facets}
\end{table*}

\begin{table*}[tp]
\centering\small
\setlength{\tabcolsep}{5pt}
\begin{adjustbox}{max width=\textwidth}
\begin{tabular}{llrrrr}
\toprule
Corpus & Retriever & Every@12 (\%) & Every 2K (\%) & Every 4K (\%) & Every 8K (\%) \\
\midrule
Gemma & BM25 body & 51.85 & 67.41 & 72.68 & 80.52 \\
Gemma & BM25 tags+body & 64.05 & 74.80 & 80.40 & 86.23 \\
Gemma & Dense body chunks & 43.11 & 68.65 & 79.06 & 90.59 \\
Gemma & Dense tags+body chunks & 56.66 & 79.40 & 88.02 & 95.07 \\
Gemma & Hybrid body & 54.20 & 78.95 & 86.00 & 91.27 \\
Gemma & Hybrid tags+body & 67.19 & 84.66 & 90.59 & 95.07 \\
Gemma & Native & 75.48 & 87.23 & 92.16 & 95.74 \\
Qwen & BM25 body & 51.85 & 67.41 & 72.68 & 80.52 \\
Qwen & BM25 tags+body & 63.72 & 75.03 & 79.51 & 85.55 \\
Qwen & Dense body chunks & 43.11 & 68.65 & 79.06 & 90.59 \\
Qwen & Dense tags+body chunks & 56.33 & 77.27 & 85.67 & 94.29 \\
Qwen & Hybrid body & 54.20 & 78.95 & 86.00 & 91.27 \\
Qwen & Hybrid tags+body & 66.63 & 83.09 & 89.47 & 94.40 \\
Qwen & Native & 75.36 & 86.45 & 91.94 & 95.63 \\
\bottomrule
\end{tabular}
\end{adjustbox}
\caption{LoCoMo matched retrieval controls: 893 questions from five conversations per model; no QA is inferred from these percentages.}\label{tab:primary-locomo}
\end{table*}

\begin{table*}[tp]
\centering\small
\setlength{\tabcolsep}{5pt}
\begin{adjustbox}{max width=\textwidth}
\begin{tabular}{llrrr}
\toprule
Corpus & Candidate policy & Every@12 (\%) & Mean notes & Body tokens retained (\%) \\
\midrule
Gemma & All notes & 100.00 & 6.212 & 100.00 \\
Gemma & Selected always & 99.77 & 5.832 & 97.30 \\
Gemma & Selected gate & 99.69 & 5.729 & 96.55 \\
Gemma & Lexical, always & 94.33 & 4.351 & 75.41 \\
Gemma & Lexical, empty gate & 83.46 & 2.478 & 45.62 \\
Qwen & All notes & 100.00 & 6.212 & 100.00 \\
Qwen & Selected always & 99.54 & 5.335 & 93.18 \\
Qwen & Selected gate & 99.39 & 5.205 & 91.71 \\
Qwen & Lexical, always & 95.02 & 4.275 & 75.41 \\
Qwen & Lexical, empty gate & 83.15 & 2.441 & 44.97 \\
\bottomrule
\end{tabular}
\end{adjustbox}
\caption{ATANT matched gate-policy controls: 1,306 questions and 179 stories per model. Every@12 equals Every@2K in this slice. Qwen keeps the historical 40\% session prior/full-case normalization; Gemma uses 30\%/candidate normalization.}\label{tab:primary-atant}
\end{table*}

\begin{table*}[tp]
\centering\small
\setlength{\tabcolsep}{5pt}
\begin{adjustbox}{max width=\textwidth}
\begin{tabular}{llrrrr}
\toprule
Question type & n & Native QA & BM25 QA & Dense QA & Hybrid QA \\
\midrule
knowledge-update & 47 & 93.62\% & 89.36\% & 91.49\% & 93.62\% \\
multi-session & 84 & 73.81\% & 63.10\% & 55.95\% & 65.48\% \\
single-session-assistant & 37 & 97.30\% & 97.30\% & 97.30\% & 97.30\% \\
single-session-preference & 23 & 69.57\% & 52.17\% & 60.87\% & 60.87\% \\
single-session-user & 43 & 97.67\% & 95.35\% & 95.35\% & 100.00\% \\
temporal-reasoning & 91 & 82.42\% & 71.43\% & 67.03\% & 81.32\% \\
\bottomrule
\end{tabular}
\end{adjustbox}
\caption{Qwen QA by question type within the same 325 questions. These descriptive subgroups do not use different runtime budgets.}\label{tab:primary-types}
\end{table*}

\clearpage

\begingroup
\makeatletter
\setlength{\@dblfptop}{0pt}
\setlength{\@dblfpsep}{18pt}
\makeatother
\section{Source-attributed published-system context}
\label{app:published-context}

Published full-system evaluations place the matched component study in a broader LongMemEval-S context. Table~\ref{tab:primary-published-context} retains full-500 results with GPT-4.1-mini answering from Mnemis v2 (Table~2), LycheeMemory V2 v2 (Table~2), and RAW-RAG v1 (Tables~15--16) \citep{tang2026mnemis,li2026lycheememory,bao2026rawrag}. TagGraph's 427/500 (85.40\%) is the development-inclusive Qwen reference, separate from the paired 325-question analysis. External values remain attributed to the reporting paper, including its baseline results; the two Mem0 scores retain their separate sources.

The shared benchmark name and answer-model family do not make these identical evaluation protocols. Mnemis specifies GPT-4.1-mini grading and imports previously reported baseline scores; its RAG row is an episode-only supplementary control. LycheeMemory specifies GPT-4o-mini grading. RAW-RAG averages three GPT-4o-mini judgments for each fixed answer. TagGraph uses GPT-4o-2024-08-06 with the official task-specific prompts. External dataset-file identity and selection histories were not independently aligned, so these values support descriptive system context rather than paired differences or equal-cost rankings.

\begin{table*}[tp]
\centering\small
\setlength{\tabcolsep}{5pt}
\begin{adjustbox}{max width=\textwidth}
\begin{tabular}{llrl}
\toprule
Method & Reporting source & QA & Judge / scoring \\
\midrule
TagGraph, Qwen & Our full-500 & 85.40\% & GPT-4o-2024-08-06 \\
LycheeMemory V2 & Lychee V2, Table 2 & 92.20\% & GPT-4o-mini \\
Mnemis & Mnemis, Table 2 & 91.60\% & GPT-4.1-mini \\
RAW-RAG, text-embedding-3-small & RAW-RAG, Table 15 & 87.53\% & GPT-4o-mini, 3 judgments \\
RAW-RAG, Qwen3 & RAW-RAG, Table 16 & 89.93\% & GPT-4o-mini, 3 judgments \\
Mem0 & Mnemis, Table 2 & 80.80\% & Imported baseline score \\
Mem0 & Lychee V2, Table 2 & 71.20\% & Source: GPT-4o-mini \\
A-Mem & Lychee V2, Table 2 & 71.60\% & Source: GPT-4o-mini \\
Nemori & Lychee V2, Table 2 & 74.60\% & Source: GPT-4o-mini \\
TiMem & Lychee V2, Table 2 & 75.80\% & Source: GPT-4o-mini \\
RAG, episodes only & Mnemis, Table 2 & 72.60\% & GPT-4.1-mini \\
\bottomrule
\end{tabular}
\end{adjustbox}
\caption{Source-attributed full-500 LongMemEval-S context with GPT-4.1-mini answering. TagGraph uses S-cleaned and includes development questions; external dataset bytes and selection histories are not aligned. RAW-RAG averages three judgments per answer. Mnemis imports its Mem0 score; that imported grader is not independently established. Literature values are not our reproductions or paired comparisons.}\label{tab:primary-published-context}
\end{table*}

Token boundaries explain which resource comparisons are interpretable (Table~\ref{tab:primary-published-tokens}). TagGraph's full-500 means are 5,896.93 source-body tokens and 7,140.80 reader input/output tokens; the latter includes the formatted prompt, question, and generated answer. LycheeMemory's 8.88K query tokens include generative planning and answering; its reported A-Mem reference uses 15.46K. Those counts exclude embedding, non-generative retrieval, and judging. RAW-RAG counts formatted reader evidence, excluding the outer prompt and question. Mnemis specifies count-based retrieval limits; no token mean is inferred here.

RAW-RAG's 5K-cap intervention is a separate result: it reports 89.20\% at 4,144.4 mean formatted-evidence tokens (Table~23), versus 87.53\% at 11,355.6 in the native setting. The intervention disables turn expansion while retaining selected chunks and regenerates answers and judgments. Its 89.93\% Qwen3 result instead changes the embedding and reranking backbones; the native token mean is not assigned to that setting. These distinctions preserve the accuracy--resource pairs reported by each source.

\begin{table*}[tp]
\centering\small
\setlength{\tabcolsep}{5pt}
\begin{adjustbox}{max width=\textwidth}
\begin{tabular}{lrrl}
\toprule
Setting & QA & Mean tokens & Accounting boundary \\
\midrule
TagGraph, Qwen full-500 & 85.40\% & 5896.93 & Source bodies only \\
TagGraph, Qwen full-500 & 85.40\% & 7140.80 & Reader input + output \\
A-Mem, reported by Lychee & 71.60\% & 15.46K & Query generative input + output \\
LycheeMemory V2 & 92.20\% & 8.88K & Planning + answering input + output \\
RAW-RAG, native & 87.53\% & 11,355.6 & Formatted reader evidence \\
RAW-RAG, 5K cap & 89.20\% & 4,144.4 & Formatted reader evidence \\
RAW-RAG, Qwen3 & 89.93\% & Not independently aligned & Separate retrieval backbones \\
Mnemis & 91.60\% & Not independently aligned & Count-based policy; no inferred mean \\
\bottomrule
\end{tabular}
\end{adjustbox}
\caption{Full-500 accuracy and available token means, with each source boundary retained. TagGraph reader input/output excludes ingestion and judging; Lychee query counts also include planning. RAW-RAG counts formatted evidence without the outer prompt or question. K denotes thousands. Different boundaries and judge protocols prevent interpreting this table as an equal-cost ranking.}\label{tab:primary-published-tokens}
\end{table*}

\clearpage
\endgroup

\newcommand{\taggraphWorkedExamplePanel}{%
\section{A version-matched worked example}
\label{app:worked-example}
\begingroup
\centering\small
\begin{tabular}{@{}p{0.10\textwidth}p{0.45\textwidth}p{0.36\textwidth}@{}}
\toprule
\textbf{Stage} & \textbf{Preserved evidence / index} & \textbf{Saved outcome} \\
\midrule
Question & \multicolumn{2}{p{0.83\textwidth}}{What is the total number of days I spent in Japan and Chicago?} \\
Admission & Both annotated notes are present. & 227 stored notes $\to$ 161 candidates. \\
A & 2023-05-23: ``I had some great Italian food during my last 4-day trip to Chicago.\textquotedblright{} & Rank 3; 431 body tokens. \\
 & {\scriptsize\path{#when:duration/chicago_trip/4_days}} & 2K: retained; 4K: retained. \\
B & 2023-05-29: ``I went to Japan before from April 15th to 22nd\textquotedblright{} & Rank 5; 551 body tokens. \\
 & {\scriptsize\path{#when:temporal/user/visit_japan/april_15th_to_22nd}} & 2K: omitted; 4K: retained. \\
Packing & 2K: A only; 4K: A and B. & 2048 / 4088 used body tokens. \\
Saved QA & Top-12 context: 5,201 body tokens. & Answer: 12 days; judge accepted. \\
\bottomrule
\end{tabular}
\captionof{figure}{One frozen Qwen S-cleaned example (\texttt{3fdac837}). Source excerpts and stored tag labels are shown alongside saved admission, ranking, packing and QA outputs. Tags are index metadata and are removed from reader evidence. The benchmark accepts 11 or 12 days under different date-counting conventions. The 2K/4K rows concern retrieval, not newly generated answers. The case is illustrative and selected after inspection.}\label{fig:worked-example}

\par\endgroup
\vspace{\baselineskip}
}
\makeatletter
\if@twocolumn
\twocolumn[%
\section{A version-matched worked example}
\label{app:worked-example}
\begingroup
\centering\small
\begin{tabular}{@{}p{0.10\textwidth}p{0.45\textwidth}p{0.36\textwidth}@{}}
\toprule
\textbf{Stage} & \textbf{Preserved evidence / index} & \textbf{Saved outcome} \\
\midrule
Question & \multicolumn{2}{p{0.83\textwidth}}{What is the total number of days I spent in Japan and Chicago?} \\
Admission & Both annotated notes are present. & 227 stored notes $\to$ 161 candidates. \\
A & 2023-05-23: ``I had some great Italian food during my last 4-day trip to Chicago.\textquotedblright{} & Rank 3; 431 body tokens. \\
 & {\scriptsize\path{#when:duration/chicago_trip/4_days}} & 2K: retained; 4K: retained. \\
B & 2023-05-29: ``I went to Japan before from April 15th to 22nd\textquotedblright{} & Rank 5; 551 body tokens. \\
 & {\scriptsize\path{#when:temporal/user/visit_japan/april_15th_to_22nd}} & 2K: omitted; 4K: retained. \\
Packing & 2K: A only; 4K: A and B. & 2048 / 4088 used body tokens. \\
Saved QA & Top-12 context: 5,201 body tokens. & Answer: 12 days; judge accepted. \\
\bottomrule
\end{tabular}
\captionof{figure}{One frozen Qwen S-cleaned example (\texttt{3fdac837}). Source excerpts and stored tag labels are shown alongside saved admission, ranking, packing and QA outputs. Tags are index metadata and are removed from reader evidence. The benchmark accepts 11 or 12 days under different date-counting conventions. The 2K/4K rows concern retrieval, not newly generated answers. The case is illustrative and selected after inspection.}\label{fig:worked-example}

\par\endgroup
\vspace{\baselineskip}
]
\else
\section{A version-matched worked example}
\label{app:worked-example}
\begingroup
\centering\small
\begin{tabular}{@{}p{0.10\textwidth}p{0.45\textwidth}p{0.36\textwidth}@{}}
\toprule
\textbf{Stage} & \textbf{Preserved evidence / index} & \textbf{Saved outcome} \\
\midrule
Question & \multicolumn{2}{p{0.83\textwidth}}{What is the total number of days I spent in Japan and Chicago?} \\
Admission & Both annotated notes are present. & 227 stored notes $\to$ 161 candidates. \\
A & 2023-05-23: ``I had some great Italian food during my last 4-day trip to Chicago.\textquotedblright{} & Rank 3; 431 body tokens. \\
 & {\scriptsize\path{#when:duration/chicago_trip/4_days}} & 2K: retained; 4K: retained. \\
B & 2023-05-29: ``I went to Japan before from April 15th to 22nd\textquotedblright{} & Rank 5; 551 body tokens. \\
 & {\scriptsize\path{#when:temporal/user/visit_japan/april_15th_to_22nd}} & 2K: omitted; 4K: retained. \\
Packing & 2K: A only; 4K: A and B. & 2048 / 4088 used body tokens. \\
Saved QA & Top-12 context: 5,201 body tokens. & Answer: 12 days; judge accepted. \\
\bottomrule
\end{tabular}
\captionof{figure}{One frozen Qwen S-cleaned example (\texttt{3fdac837}). Source excerpts and stored tag labels are shown alongside saved admission, ranking, packing and QA outputs. Tags are index metadata and are removed from reader evidence. The benchmark accepts 11 or 12 days under different date-counting conventions. The 2K/4K rows concern retrieval, not newly generated answers. The case is illustrative and selected after inspection.}\label{fig:worked-example}

\par\endgroup
\vspace{\baselineskip}

\fi
\makeatother

The frozen Qwen example in Figure~\ref{fig:worked-example} follows one question through preserved source text, stored tags, candidate admission, final ranking, and context packing. The question asks for the combined duration of visits to Japan and Chicago. Two annotated source notes contain the Japan date range and the four-day Chicago visit. Their user passages match the original benchmark messages, and the displayed tag labels come from those same notes in the pinned corpus snapshot.

Both notes survive admission and rank among the first five results, yet the saved 2K whole-body context omits the Japan note. The 4K context retains both, localizing this example's incomplete evidence delivery to packing rather than ingestion or admission. The existing top-12 QA context contains both and yields an accepted answer of 12 days; the benchmark also accepts 11 days under a different date-counting convention. No answer at 2K or 4K is generated or inferred from these retrieval outcomes.

\makeatletter
\if@twocolumn\newpage\fi
\makeatother
The example retains the Qwen \texttt{lastgold\_combined\_n50\_max30} profile and corpus snapshot used by the primary comparison. It is selected after inspection as the lexicographically first multi-session question with exactly two supports, complete evidence at top-12 and 4K, incomplete evidence at 2K, and an accepted saved QA answer. It illustrates the inspectable stage boundaries, not their prevalence or an algorithmic repair. The saved candidate memberships, complete ranking, body costs, packed sets, source identities and matching cached reader request are checked by \texttt{python3} \path{tools/build_worked_example.py} \texttt{--check}; the trace and source hashes are retained in \path{worked_example_manifest.json}.

\end{document}